%% file: main.tex
\PassOptionsToPackage{breaklinks}{hyperref}
\documentclass[10pt, logo, twocolumn, copyright]{nvidiatechreport}

\newcommand{\customdate}{2026-12-03}

\usepackage{xspace}
\usepackage{etoolbox}
\usepackage[numbers,sort&compress]{natbib}
\usepackage[font=footnotesize,skip=3pt,subrefformat=parens]{subcaption}
\makeatletter
\DeclareRobustCommand\onedot{\futurelet\@let@token\@onedot}
\def\@onedot{\ifx\@let@token.\else.\null\fi\xspace}
\def\eg{\emph{e.g}\onedot}

\makeatother

\renewcommand{\floatpagefraction}{0.99}

\renewcommand{\dblfloatpagefraction}{0.99}

\newcommand{\paragrapht}[1]{\noindent\textbf{#1}}

\input{preamble}

\usepackage[capitalize]{cleveref}
\crefname{section}{Sec.}{Secs.}
\Crefname{section}{Section}{Sections}
\Crefname{table}{Table}{Tables}
\crefname{table}{Tab.}{Tabs.}

\newcommand{\maketitlesupplementary}{%
  \clearpage
  \section*{Appendix}
  \setcounter{section}{0}\setcounter{table}{0}\setcounter{figure}{0}\setcounter{equation}{0}%
  \renewcommand{\thesection}{\Alph{section}}%
  \renewcommand{\thetable}{S\arabic{table}}%
  \renewcommand{\thefigure}{S\arabic{figure}}%
  \renewcommand{\theequation}{S\arabic{equation}}%
  \renewcommand{\theHsection}{S.\Alph{section}}%
  \renewcommand{\theHtable}{S.Tab.\arabic{table}}%
  \renewcommand{\theHfigure}{S.Fig.\arabic{figure}}%
  \renewcommand{\theHequation}{S.Eq.\arabic{equation}}%
}

\title{Agentic Geometric Perception}

\author{Seokju Cho$^{1,4,\dagger}$, Chan Hee Song$^{1}$, Abhishek Badki$^{1}$, Hang Su$^{1}$, Bowen Wen$^{1}$, Ryo Hachiuma$^{1}$, Byung-Kwan Lee$^{1}$, Siyi Chen$^{2}$, Valts Blukis$^{1}$, Chiao-An Yang$^{3}$, Sifei Liu$^{1}$, Stan Birchfield$^{1}$, Jan Kautz$^{1}$, Seungryong Kim$^{4}$, Yu-Chiang Frank Wang$^{1}$, Min-Hung Chen$^{1}$
\\
\vspace{2mm}
{\normalsize $^{1}$NVIDIA \quad $^{2}$University of Michigan, Ann Arbor \quad $^{3}$Purdue University \quad $^{4}$KAIST} \\}

\correspondingauthor{$^{\dagger}$Work done during an internship at NVIDIA.}

\input{sec/0_abstract}

\newcommand{\teasercontent}{%
  {\centering
  \includegraphics[width=\linewidth]{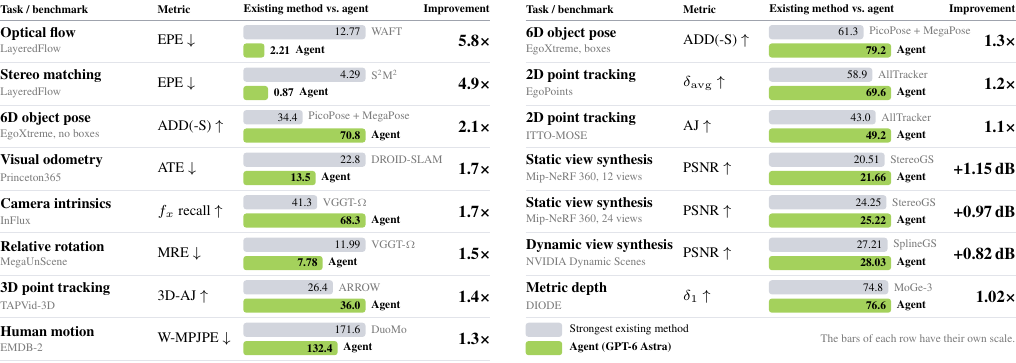}
  \captionof{figure}{\textbf{Agentic geometric perception across all benchmarks.}
    The agent is compared with the strongest existing method on the main metric, on the 15 of 16 benchmark settings where it is more accurate.}
  \label{fig:teaser}
  \par}
  \vskip 8pt
}

\begin{document}
\maketitle
\input{sec/1_intro_luke}

\input{sec/2_related}
\input{sec/3_method}
\input{sec/4_experiments}

\input{sec/5_analysis_luke}
\input{sec/6_conclusion}

\input{sec/X_suppl}

\clearpage
{
    \small
    \bibliographystyle{ieeenat_fullname}
    \bibliography{main}
}

\end{document}

%% file: preamble.tex
\usepackage{iftex}

\usepackage{colortbl}
\usepackage[most]{tcolorbox}
\definecolor{ngreen}{RGB}{118,185,0}
\newcounter{findingcounter}
\newcommand{\finding}[2]{
    \refstepcounter{findingcounter}
    \begin{tcolorbox}[
        colback=white!90!gray,
        colframe=ngreen,
        arc=2pt,
        boxsep=3pt,
        left=10pt,
        right=10pt,
        top=0pt,
        bottom=0pt,
        boxrule=0.8pt,
        enhanced jigsaw
    ]
        \textbf{Finding~\arabic{findingcounter}.}~\textbf{#1} #2
    \end{tcolorbox}
    \vspace{-0.1cm}
}
\usepackage{multirow}
\definecolor{rankAcol}{RGB}{255,190,190}
\definecolor{rankBcol}{RGB}{255,222,186}
\definecolor{rankCcol}{RGB}{255,244,192}
\definecolor{gaincol}{rgb}{0.00,0.50,0.20}
\definecolor{losscol}{rgb}{0.78,0.10,0.10}
\newcommand{\gain}[1]{{\scriptsize\textcolor{gaincol}{#1}}}
\newcommand{\loss}[1]{{\scriptsize\textcolor{losscol}{#1}}}
\newcommand{\rankA}[1]{\cellcolor{rankAcol}#1}
\newcommand{\rankB}[1]{\cellcolor{rankBcol}#1}
\newcommand{\rankC}[1]{\cellcolor{rankCcol}#1}

%% file: sec/0_abstract.tex
\begin{abstract}
AI agents enable a new paradigm of problem solving in which they dynamically compose tools, inspect intermediate results, and adapt their strategies rather than following a fixed procedure.
We explore this capability in geometric perception, the recovery of 3D structure and motion from visual observations, where images and videos captured in the wild may require different sources of evidence and reasoning strategies.
Existing methods, whether feed-forward, optimization-based, or their combination, follow inference procedures designed in advance, limiting their ability to handle unexpected inputs and to correct errors.
We introduce \textit{Agentic Geometric Perception}, a formulation in which an agent uses test-time computation to search over the inference procedure itself.
We instantiate this formulation with an off-the-shelf coding agent that, given images or video, a natural language task description, and existing methods as tools, writes and executes a program tailored to each sample without task-specific training.
Across 12 tasks spanning camera and object pose estimation, point tracking, and view synthesis, this minimal instantiation outperforms the strongest existing method in 15 of 16 benchmark settings, with accuracy improvements of up to 5.8$\times$.
Beyond improving accuracy, the programs constructed by the agent reveal useful combinations of information and geometric reasoning, suggesting directions for future geometric perception methods.
\end{abstract}

%% file: sec/1_intro_luke.tex
\section{Introduction}
\label{sec:intro}
\input{sec/figures/fig_overview}

Unlike traditional pipelines with a predetermined execution path, AI agents can decide at run time which tools to invoke, assess intermediate outputs, and change direction when an initial attempt fails.
Recent advances in language agents have demonstrated the benefits of using test-time computation to explore and verify candidate solutions~\cite{wei2022chain,snell2024scaling,jaech2024openai,guo2025deepseek}, while coding agents have shown that complex tasks can be solved by writing and executing programs~\cite{jimenez2024swe,yang2024swe}.
One area where such flexibility may be particularly valuable is geometric perception, the recovery of 3D structure and motion from visual observations.
Geometric perception underlies applications such as robotics, autonomous driving, and augmented reality~\cite{cadena2016past,geiger2012we,klein2007parallel}, and is increasingly applied to images and videos captured in the wild, where viewpoints, camera motion, and scene content are difficult to anticipate when a method is designed or trained.
Different inputs may therefore require different sources of evidence and ways of reasoning about geometry, making geometric perception a natural setting for agents that can adapt their inference procedures to each input.

Existing methods in geometric perception largely follow two paradigms.
Feed-forward models predict geometry in a single pass~\cite{yang2024depth,wang2025moge,wang2024dust3r,wang2025vggt,wang2026vggt}, whereas test-time optimization fits each input by minimizing a predefined objective over geometric variables~\cite{triggs1999bundle,campos2021orb,teed2021droid,lipson2024deep}, scene representations~\cite{mildenhall2021nerf,kerbl20233d}, or network weights~\cite{luo2020consistent,sun2020test,wang2020tent}.
Recently, a growing number of methods combine the two paradigms by optimizing over feed-forward predictions~\cite{li2025megasam,murai2025mast3r,maggio2026vggt}.
In every case, however, the inference procedure is designed in advance and applied identically to every input, including which models are used, how their outputs are combined, and which objective is minimized.
Such a fixed procedure relies on assumptions about which cues are informative, yet these assumptions often break down in the long tail of real-world data, such as relative pose estimation with little or no view overlap and point tracking under abrupt camera motion.
When they fail, the issue is not merely an uncorrected error.
Feed-forward models may not recognize that their predictions are unreliable, while test-time optimization remains confined to a predefined objective and initialization rather than switching to an alternative source of evidence or problem formulation.

In this work, we introduce \textbf{Agentic Geometric Perception}, a formulation in which an agent uses test-time computation to search over the inference procedure itself (\cref{fig:overview}).
The agent receives a single sample of a task (images or video), along with a natural language description that specifies the input and output formats and the available tools, namely existing feed-forward and optimization-based methods.
The agent then writes and executes a program tailored to that sample, deciding on its own how to use the tools.
For instance, it may invoke several tools, cross-validate their outputs, transform the input to obtain additional evidence, or verify intermediate hypotheses with sample-specific signals.
Unlike test-time optimization, in which the designer fixes the variables and objective in advance, our formulation lets the agent search over programs.
Therefore, when one strategy fails on an input, the agent can pivot to an entirely different source of evidence or geometric cue (\cref{fig:cases}).

We instantiate this formulation with off-the-shelf coding agents, such as Codex and Claude Code, while keeping this instantiation minimal.
The prompt is not tuned for any individual task or benchmark, and it prescribes no task-specific strategy or procedural hints, other than instructing the agent to do its best.
Across 12 tasks, covering camera geometry, point tracking, object and human pose, dense prediction, and view synthesis, the agent with GPT-6 Astra achieves higher accuracy than the strongest existing method in 15 of 16 benchmark settings, and the agent with other frontier models exhibits a similar tendency. Beyond improving accuracy, the inference procedures constructed by the agents reveal which sources of information and geometric reasoning may be useful for each task, offering insights that could guide the design of future geometric perception methods.

In summary, our contributions are as follows.
\begin{itemize}[topsep=0pt,partopsep=0pt]
\item We introduce agentic geometric perception, a formulation in which test-time computation is used to search over programs for each input, rather than to optimize predefined variables under a fixed objective.
\item We show that a minimal instantiation of this formulation, using off-the-shelf coding agents with existing methods as tools, outperforms the strongest existing methods in 15 of 16 benchmark settings, by factors of up to 5.8.
\item We analyze the constructed programs and demonstrate that the gains arise from sample-specific strategies unattainable by fixed procedures, surpassing both a per-sample oracle over existing methods (12 of 15 settings) and a fixed program written by the agent (13 of 15).
\end{itemize}

\input{sec/figures/fig_cases}

%% file: sec/figures/fig_overview.tex
\begin{figure*}[t]
  \centering
  \includegraphics[width=\textwidth]{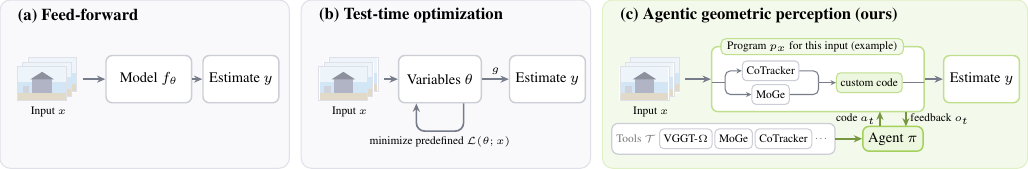}
  \caption{\textbf{Fixed versus searched inference procedures.}
    (a) Feed-forward models predict the output $y$ from the input $x$ in a single network evaluation.
    (b) Test-time optimization fits variables $\theta$ to each input by minimizing a predefined objective $\mathcal{L}$ and reads the output from the fitted variables through $g$.
    In both cases, the inference procedure is designed in advance and applied identically to every input.
    (c) Agentic geometric perception instead uses test-time computation to search over the inference procedure itself: an agent $\pi$ writes and executes a program $p_x$ tailored to each input, with existing methods as tools $\mathcal{T}$.
    The program shown is one example.}
  \label{fig:overview}
\end{figure*}

%% file: sec/figures/fig_cases.tex
\begin{figure*}[t]
  \centering
  \includegraphics[width=\linewidth]{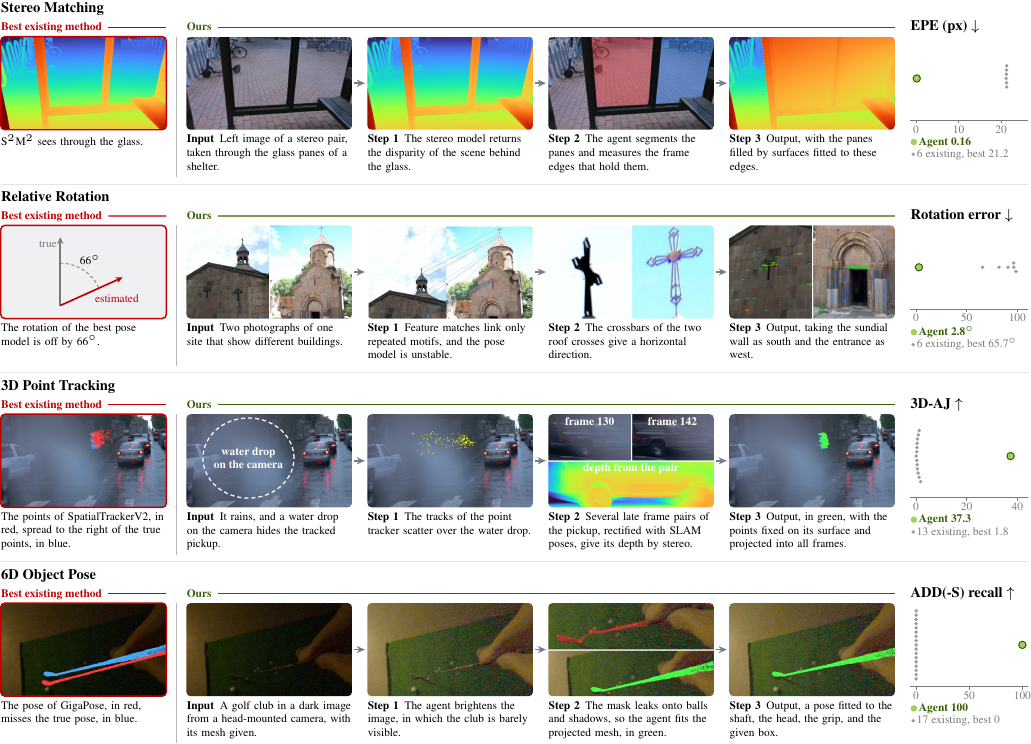}
  \caption{\textbf{Sample-specific adaptation when standard visual cues fail.}
    In each row, the leftmost panel, framed in red, shows the output of the best existing method on the input (for stereo matching, the strongest method on the benchmark; for relative rotation, the size of its error).
    The remaining panels follow one session of the agent (Ours) from the input to its output, through outputs of the tools and images that the agent rendered to verify its hypotheses.
    The plot on the right compares the agent with all existing methods on that input.}
  \label{fig:cases}
\end{figure*}

%% file: sec/2_related.tex
\section{Related Work}
\label{sec:related}

\paragraph{Geometric perception with a fixed inference procedure.}
Feed-forward models trained on large-scale data have become the dominant approach to many geometric perception tasks, including monocular depth and geometry estimation~\cite{yang2024depth,wang2025moge,kong2026fine}, multi-view reconstruction~\cite{wang2024dust3r,wang2025vggt,wang2026vggt,wang2026pi,keetha2026mapanything,lin2025depth}, and 3D point tracking, where trajectories are obtained either by lifting 2D tracks with estimated depth~\cite{cho2025seurat,ngo2025delta,ngo2025deltav2,xiao2025spatialtracker} or by regressing time-varying geometry from video~\cite{feng2025st4rtrack,karhade2025any4d,badki2026l4p,cheng2026mose3,luo20264rc,jeon2026point4d,jiang2026omnix}.
Test-time optimization instead refines an estimate for each input under a predefined objective, as in bundle adjustment~\cite{triggs1999bundle}, structure-from-motion~\cite{schoenberger2016sfm}, and visual SLAM~\cite{campos2021orb,teed2021droid,teed2023deep,lipson2024deep}, and related methods update network parameters with self-supervised objectives~\cite{sun2020test,wang2020tent}.
Novel view synthesis is commonly solved in the same manner, by fitting a scene representation to the photographs of each scene under a photometric objective, for static scenes~\cite{kerbl20233d}, including the sparse-view setting~\cite{zhu2024fsgs,park2025dropgaussian,yuan2026stereogs}, and for dynamic scenes captured by a monocular video~\cite{gao2021dynamic,lei2025mosca,park2025splinegs}.
Recent systems combine the two by optimizing over feed-forward predictions~\cite{li2025megasam,murai2025mast3r,maggio2026vggt,deng2025vggtlongchunkitloop}.
In all of these methods, the inference procedure is fixed in advance and applied identically to every input, so failures on inputs outside the cases considered during design often go undetected.
Rather than proposing another such method, we expose existing ones as tools and search over how they are used for each input.

\paragrapht{Test-time computation and coding agents.}
In language modeling, spending more computation at test time has substantially improved performance on challenging problems, through chain-of-thought prompting~\cite{wei2022chain} and reasoning models trained with reinforcement learning~\cite{jaech2024openai,guo2025deepseek}, and can be more effective than scaling model parameters~\cite{snell2024scaling}.
In parallel, coding agents that write and execute code have been shown to resolve real-world software issues and to carry out long-horizon tasks~\cite{jimenez2024swe,yang2024swe}.
We bring these two developments to geometric perception, using off-the-shelf coding agents without task-specific training.

\paragrapht{Tool-augmented VLMs and agentic perception.}
Visual programming~\cite{gupta2023visual,suris2023vipergpt}, tool-using multimodal models~\cite{hu2024visual,wu2024v,shao2024visual,zheng2026deepeyes}, and 3D reasoning agents such as SpatialClaw~\cite{cho2026spatialclaw} invoke perception modules or code, but target question answering with textual outputs rather than estimating geometric quantities.
Concurrent scene-as-code works~\cite{li2026lego,shen20264dcodebench,huang2026litereality} synthesize executable graphics scripts as 3D assets, whereas we write programs to define the inference procedure.
Recent and concurrent task-specific agents either train routers to select among frozen depth or pose experts~\cite{zhu2026depthagent,gu2026agentic}, a selection paradigm upper-bounded by our per-sample oracle (\cref{tab:gain_distribution}), or craft a dedicated optimization loop for object tracking~\cite{mazur2026agentstar}.
Unlike these task-specific workflows, we show across 12 tasks that per-sample program search lets a single training-free instantiation combine alternative cues and geometry to produce accurate estimates that none of the underlying methods can reach.

%% file: sec/3_method.tex
\section{Agentic Geometric Perception}
\label{sec:method}

We first formalize agentic geometric perception as a search over the inference procedure, expressed as a program tailored to each input, and contrast this formulation with feed-forward inference and test-time optimization (\cref{sec:method_formulation,fig:overview}).
We then describe the minimal harness that instantiates this formulation with off-the-shelf coding agents, including the existing methods exposed as tools (\cref{sec:method_harness}).

\input{sec/figures/fig_method}
\subsection{Problem formulation}
\label{sec:method_formulation}

Consider a geometric perception task in which an input $x$ (\eg, an image pair or a video together with its camera intrinsics) must be mapped to an output $y$ (\eg, a relative rotation, a set of 3D trajectories, or a camera trajectory), and the prediction is scored by a task metric $\mathcal{M}(y, y^{\ast})$ against the ground truth $y^{\ast}$.

\paragrapht{Feed-forward perception}
computes $y = f_\theta(x)$ with a fixed network $f_\theta$.
Since the weights $\theta$ are fixed after training, the network may produce inaccurate outputs on out-of-distribution inputs.

\paragrapht{Test-time optimization}
fits a set of variables $\theta$ to each input by minimizing a predefined objective $\mathcal{L}$, such as photometric or reprojection error, and reads the output from the fitted variables,
\begin{equation}
  \theta^{\ast}(x) = \arg\min_{\theta}\, \mathcal{L}(\theta; x), \qquad y = g\big(\theta^{\ast}(x);\, x\big).
  \label{eq:tto}
\end{equation}
The variables $\theta$ may be the output itself, such as camera poses and 3D points in bundle adjustment and visual SLAM, in which case $g$ simply returns $\theta$.
They may also be a scene representation such as a neural radiance field~\cite{mildenhall2021nerf} or 3D Gaussians~\cite{kerbl20233d}, from which $g$ extracts or renders the output, or the weights of a network, in which case $y = g(\theta;x) = f_\theta(x)$.
Feed-forward predictions may serve as the initialization or as a part of the objective, which gives the combined methods mentioned above.
In every case, the variables, the objective $\mathcal{L}$, and the pipeline around $g$ are designed in advance and applied identically to every input.
When the objective $\mathcal{L}$ does not capture the failure mode of a given input, for example when two views share little visible content, the optimization may converge to an inaccurate solution.

\input{sec/tables/tab_main}
\paragrapht{Agentic geometric perception}
instead uses test-time computation to search over the inference procedure itself.
Let $\mathcal{T}$ be a set of existing feed-forward and optimization-based methods exposed as tools, and let $\mathcal{P}$ denote the space of programs that compose these tools with arbitrary code.
We seek a program $p_x \in \mathcal{P}$ tailored to the input $x$ and output $y = p_x(x)$.
Since $y^{\ast}$ is unavailable at test time, the search cannot optimize $\mathcal{M}$ directly.
The agent, a policy $\pi$, composes the program sequentially.
At step $t$ it emits an action
\begin{equation}
  a_t \sim \pi(\,\cdot \mid x, h_t), \quad h_t = (a_1, o_1, \dots, a_{t-1}, o_{t-1}),
  \label{eq:agent}
\end{equation}
typically a piece of code that invokes tools, processes their outputs, or renders a hypothesis, and receives an observation $o_t$ from the execution environment.
The program $p_x$ is the executed trace $(a_1, \dots, a_T)$, and the episode ends when the agent commits to an output.

This formulation differs from test-time optimization in two respects.
First, the search is over programs rather than parameters, so the agent may decide which tools to invoke, how to combine and post-process their outputs, and which estimates to discard.
Second, the criterion for accepting a hypothesis is chosen per input rather than fixed in advance.
The agent verifies intermediate hypotheses with signals chosen for that input, such as agreement between independent tools, geometric consistency, or a visual comparison between a rendered hypothesis and the observed image.

\subsection{Agent harness}
\label{sec:method_harness}

The formulation above leaves open how the policy $\pi$ and the tool set $\mathcal{T}$ are realized in practice.
We instantiate this formulation with a harness (\cref{fig:method}) that provides the agent with an execution environment, the perception tools, and a task description.
This instantiation is kept minimal and shared across all tasks, so that the observed improvements can be attributed to the formulation rather than to task-specific engineering.
Specifically, we use off-the-shelf coding agents without modification, e.g., Claude Code or Codex.

\paragrapht{Execution environment.}
Each sample is processed in a fresh, isolated container.
The inputs are mounted read-only, and the container has no internet access.
The agent can execute arbitrary shell commands and Python code, inspect any image it reads or generates (inputs, crops, plots, and renderings), and call the perception tools described below.

\paragrapht{Perception tools.}
We expose the same set of existing models for every task, with one additional model for optical flow.
They cover a broad range of geometric perception, such as multi-view reconstruction, monocular geometry, and point tracking.
Each method is provided to the agent with a short documentation string, and we use the official code and pretrained weights released by the authors of each method.
In addition to these methods, the agent has access to task I/O helpers, a default baseline wrapper where applicable, a headless renderer (e.g., Blender), and standard scientific Python libraries.

\paragrapht{Task description.}
The agent receives a single task description that specifies the task, the input and output formats, the coordinate conventions, and the available tools.
It also states an output format that every submission must satisfy, together with a validator that checks the format.
We provide neither few-shot examples nor task-specific strategies beyond this description, and withhold ground-truth information from both the container and the validator to prevent leakage.

\paragrapht{Budget.}
The description suggests a wall-clock budget per sample, and each container is terminated after a time limit.

%% file: sec/figures/fig_method.tex
\begin{figure}[t]
  \centering
  \includegraphics[width=\columnwidth]{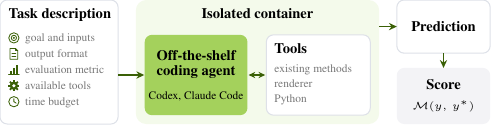}
  \caption{\textbf{Agent harness.}
    An off-the-shelf coding agent receives a task description that states the goal, the inputs, the output format, the metric, the available tools, and the time budget, and works in an isolated container with existing methods as tools.
    }
  \label{fig:method}
\end{figure}

%% file: sec/tables/tab_main.tex
\newcolumntype{G}{!{\color{black!28}\vrule width 0.4pt}}
\begin{table*}[t]
  \centering
  \caption{\textbf{Comparison with the strongest existing methods on all benchmarks.}
    For each benchmark, we report the main metric of the three strongest existing methods, each counted once, and of the agent with four language models.
    The relative change with respect to the strongest existing method is given below each agent score, in \textcolor{gaincol}{green} where the agent is more accurate and in \textcolor{losscol}{red} otherwise, and for PSNR it is the difference in dB.
    The \colorbox{rankAcol}{first}, \colorbox{rankBcol}{second}, and \colorbox{rankCcol}{third} best results of each benchmark are highlighted, and the complete comparisons are given in the appendix.
    $^\ast$Followed by the MegaPose refiner.}
  \label{tab:main}
  \small
  \setlength{\tabcolsep}{4pt}
  \newcommand{\gt}{\rule{0pt}{2.55ex}}
  \newcommand{\gb}{\rule[-1.05ex]{0pt}{0pt}}
  \newcommand{\rk}[2]{{\setlength{\fboxsep}{1.5pt}\colorbox{#1}{#2}}}
  \newcommand{\rkn}[1]{\hspace{1.5pt}#1\hspace{1.5pt}}
  \resizebox{\ifdim\width>\linewidth \linewidth\else\width\fi}{!}{%
  \begin{tabular}{@{}ll G lr G *{4}{wc{1.10cm}} @{\hspace{7pt}} G @{\hspace{7pt}} ll G lr G *{4}{wc{1.10cm}}@{}}
    \noalign{\hrule height 0.8pt}
    \gt Benchmark & \multirow{2}{*}{Metric} & \multicolumn{2}{c G}{\multirow{2}{*}{Strongest existing methods}} & GPT-6 & Claude & Gemini 4 & Kimi & Benchmark & \multirow{2}{*}{Metric} & \multicolumn{2}{c G}{\multirow{2}{*}{Strongest existing methods}} & GPT-6 & Claude & Gemini 4 & Kimi \\
    \gb{\scriptsize\textit{Task}} & & & & Astra & Opus 5.5 & Argon & K3.1 & {\scriptsize\textit{Task}} & & & & Astra & Opus 5.5 & Argon & K3.1 \\
    \arrayrulecolor{black}\hline
    \gt \multirow{3}{*}{\shortstack[l]{MegaUnScene~\cite{zhang2026emergent}\\{\scriptsize\textit{Relative rotation}}}} & \multirow{3}{*}{MRE\,$\downarrow$} & {\scriptsize VGGT-$\Omega$~\cite{wang2026vggt}} & \rkn{11.99} & \multirow{3}{*}{\shortstack{\rk{rankBcol}{7.78}\\\gain{$-$35\%}}} & \multirow{3}{*}{\shortstack{\rk{rankCcol}{8.53}\\\gain{$-$29\%}}} & \multirow{3}{*}{\shortstack{\rk{rankAcol}{7.03}\\\gain{$-$41\%}}} & \multirow{3}{*}{\shortstack{\rkn{10.31}\\\gain{$-$14\%}}} & \multirow{3}{*}{\shortstack[l]{EMDB-2~\cite{kaufmann2023emdb}\\{\scriptsize\textit{Human motion}}}} & \multirow{3}{*}{W-MPJPE\,$\downarrow$} & {\scriptsize DuoMo~\cite{wang2026duomo}} & \rkn{171.6} & \multirow{3}{*}{\shortstack{\rk{rankAcol}{132.4}\\\gain{$-$23\%}}} & \multirow{3}{*}{\shortstack{\rk{rankCcol}{139.0}\\\gain{$-$19\%}}} & \multirow{3}{*}{\shortstack{\rk{rankBcol}{138.0}\\\gain{$-$20\%}}} & \multirow{3}{*}{\shortstack{\rkn{172.4}\\\loss{$+$0\%}}}  \\
     &  & {\scriptsize MapAnything~\cite{keetha2026mapanything}} & \rkn{19.73} &  &  &  &  &  &  & {\scriptsize JOSH~\cite{liu2026joint}} & \rkn{174.7} &  &  &  &   \\
    \gb  &  & {\scriptsize Depth Anything 3~\cite{lin2025depth}} & \rkn{20.48} &  &  &  &  &  &  & {\scriptsize HTD-Refine~\cite{wei2026natural}} & \rkn{192.4} &  &  &  &   \\
    \arrayrulecolor{black!28}\hline
    \gt \multirow{3}{*}{\shortstack[l]{InFlux~\cite{liang2026influx}\\{\scriptsize\textit{Camera intrinsics}}}} & \multirow{3}{*}{$f_x$ recall\,$\uparrow$} & {\scriptsize VGGT-$\Omega$~\cite{wang2026vggt}} & \rkn{41.3} & \multirow{3}{*}{\shortstack{\rk{rankAcol}{68.3}\\\gain{$+$65\%}}} & \multirow{3}{*}{\shortstack{\rk{rankBcol}{56.1}\\\gain{$+$36\%}}} & \multirow{3}{*}{\shortstack{\rk{rankCcol}{43.6}\\\gain{$+$6\%}}} & \multirow{3}{*}{\shortstack{\rkn{30.4}\\\loss{$-$26\%}}} & \multirow{3}{*}{\shortstack[l]{HAMMER~\cite{jung2023importance}\\{\scriptsize\textit{Metric depth}}}} & \multirow{3}{*}{$\delta_1$\,$\uparrow$} & {\scriptsize Depth Anything 3~\cite{lin2025depth}} & \rk{rankBcol}{71.4} & \multirow{3}{*}{\shortstack{\rkn{68.6}\\\loss{$-$4\%}}} & \multirow{3}{*}{\shortstack{\rk{rankAcol}{74.3}\\\gain{$+$4\%}}} & \multirow{3}{*}{\shortstack{\rkn{66.4}\\\loss{$-$7\%}}} & \multirow{3}{*}{\shortstack{\rk{rankCcol}{68.9}\\\loss{$-$4\%}}}  \\
     &  & {\scriptsize VGGT~\cite{wang2025vggt}} & \rkn{35.6} &  &  &  &  &  &  & {\scriptsize MoGe-2~\cite{wang2026moge}} & \rkn{68.6} &  &  &  &   \\
    \gb  &  & {\scriptsize Depth Pro~\cite{bochkovskiy2025depth}} & \rkn{33.5} &  &  &  &  &  &  & {\scriptsize MoGe-3 (ViT-L)~\cite{kong2026fine}} & \rkn{65.2} &  &  &  &   \\
    \arrayrulecolor{black!28}\hline
    \gt \multirow{3}{*}{\shortstack[l]{Princeton365~\cite{kayan2025princeton365}\\{\scriptsize\textit{Visual odometry}}}} & \multirow{3}{*}{ATE\,$\downarrow$} & {\scriptsize DROID-SLAM~\cite{teed2021droid}} & \rkn{22.8} & \multirow{3}{*}{\shortstack{\rk{rankAcol}{13.5}\\\gain{$-$41\%}}} & \multirow{3}{*}{\shortstack{\rk{rankCcol}{16.3}\\\gain{$-$29\%}}} & \multirow{3}{*}{\shortstack{\rk{rankBcol}{14.2}\\\gain{$-$38\%}}} & \multirow{3}{*}{\shortstack{\rkn{20.5}\\\gain{$-$10\%}}} & \multirow{3}{*}{\shortstack[l]{DIODE~\cite{vasiljevic2019diode}\\{\scriptsize\textit{Metric depth}}}} & \multirow{3}{*}{$\delta_1$\,$\uparrow$} & {\scriptsize MoGe-3 (ViT-G)~\cite{kong2026fine}} & \rkn{74.8} & \multirow{3}{*}{\shortstack{\rkn{76.6}\\\gain{$+$2\%}}} & \multirow{3}{*}{\shortstack{\rk{rankAcol}{79.4}\\\gain{$+$6\%}}} & \multirow{3}{*}{\shortstack{\rk{rankBcol}{79.1}\\\gain{$+$6\%}}} & \multirow{3}{*}{\shortstack{\rk{rankCcol}{77.2}\\\gain{$+$3\%}}}  \\
     &  & {\scriptsize MegaSaM~\cite{li2025megasam}} & \rkn{24.9} &  &  &  &  &  &  & {\scriptsize UniK3D~\cite{piccinelli2025unik3d}} & \rkn{70.5} &  &  &  &   \\
    \gb  &  & {\scriptsize DPV-SLAM~\cite{lipson2024deep}} & \rkn{27.5} &  &  &  &  &  &  & {\scriptsize MoGe-2~\cite{wang2026moge}} & \rkn{70.3} &  &  &  &   \\
    \arrayrulecolor{black!28}\hline
    \gt \multirow{3}{*}{\shortstack[l]{TAPVid-3D~\cite{koppula2024tapvid}\\{\scriptsize\textit{3D point tracking}}}} & \multirow{3}{*}{3D-AJ\,$\uparrow$} & {\scriptsize ARROW~\cite{fradlin2026arrow}} & \rkn{26.4} & \multirow{3}{*}{\shortstack{\rk{rankAcol}{36.0}\\\gain{$+$36\%}}} & \multirow{3}{*}{\shortstack{\rk{rankBcol}{30.9}\\\gain{$+$17\%}}} & \multirow{3}{*}{\shortstack{\rk{rankCcol}{30.8}\\\gain{$+$17\%}}} & \multirow{3}{*}{\shortstack{\rkn{25.2}\\\loss{$-$5\%}}} & \multirow{3}{*}{\shortstack[l]{LayeredFlow~\cite{wen2024layeredflow}\\{\scriptsize stereo}\\{\scriptsize\textit{Stereo matching}}}} & \multirow{3}{*}{EPE\,$\downarrow$} & {\scriptsize S$^2$M$^2$~\cite{min2025s}} & \rkn{4.29} & \multirow{3}{*}{\shortstack{\rk{rankAcol}{0.87}\\\gain{$-$80\%}}} & \multirow{3}{*}{\shortstack{\rk{rankBcol}{1.27}\\\gain{$-$70\%}}} & \multirow{3}{*}{\shortstack{\rk{rankCcol}{1.36}\\\gain{$-$68\%}}} & \multirow{3}{*}{\shortstack{\rkn{6.97}\\\loss{$+$62\%}}}  \\
     &  & {\scriptsize SpatialTrackerV2~\cite{xiao2025spatialtracker}} & \rkn{20.9} &  &  &  &  &  &  & {\scriptsize FoundationStereo~\cite{wen2025foundationstereo}} & \rkn{6.73} &  &  &  &   \\
    \gb  &  & {\scriptsize 4RC~\cite{luo20264rc}} & \rkn{20.1} &  &  &  &  &  &  & {\scriptsize Stereo Anywhere~\cite{Bartolomei_2025_CVPR}} & \rkn{9.29} &  &  &  &   \\
    \arrayrulecolor{black!28}\hline
    \gt \multirow{3}{*}{\shortstack[l]{EgoPoints~\cite{darkhalil2025egopoints}\\{\scriptsize\textit{2D point tracking}}}} & \multirow{3}{*}{$\delta_{avg}$\,$\uparrow$} & {\scriptsize AllTracker~\cite{harley2025alltracker}} & \rkn{58.9} & \multirow{3}{*}{\shortstack{\rk{rankAcol}{69.6}\\\gain{$+$18\%}}} & \multirow{3}{*}{\shortstack{\rk{rankCcol}{65.0}\\\gain{$+$10\%}}} & \multirow{3}{*}{\shortstack{\rk{rankBcol}{66.7}\\\gain{$+$13\%}}} & \multirow{3}{*}{\shortstack{\rkn{64.6}\\\gain{$+$10\%}}} & \multirow{3}{*}{\shortstack[l]{LayeredFlow~\cite{wen2024layeredflow}\\{\scriptsize flow}\\{\scriptsize\textit{Optical flow}}}} & \multirow{3}{*}{EPE\,$\downarrow$} & {\scriptsize WAFT~\cite{wang2026waft}} & \rkn{12.77} & \multirow{3}{*}{\shortstack{\rk{rankAcol}{2.21}\\\gain{$-$83\%}}} & \multirow{3}{*}{\shortstack{\rk{rankCcol}{6.03}\\\gain{$-$53\%}}} & \multirow{3}{*}{\shortstack{\rk{rankBcol}{6.02}\\\gain{$-$53\%}}} & \multirow{3}{*}{\shortstack{\rkn{17.86}\\\loss{$+$40\%}}}  \\
     &  & {\scriptsize LocoTrack~\cite{cho2024local}} & \rkn{55.3} &  &  &  &  &  &  & {\scriptsize CCMR+~\cite{jahedi2024ccmr}} & \rkn{15.15} &  &  &  &   \\
    \gb  &  & {\scriptsize CoTracker3~\cite{karaev2025cotracker3}} & \rkn{53.3} &  &  &  &  &  &  & {\scriptsize RAFT, fine-tuned~\cite{wen2024layeredflow}} & \rkn{15.29} &  &  &  &   \\
    \arrayrulecolor{black!28}\hline
    \gt \multirow{3}{*}{\shortstack[l]{ITTO-MOSE~\cite{demler2026tracker}\\{\scriptsize\textit{2D point tracking}}}} & \multirow{3}{*}{AJ\,$\uparrow$} & {\scriptsize AllTracker~\cite{harley2025alltracker}} & \rkn{43.0} & \multirow{3}{*}{\shortstack{\rk{rankAcol}{49.2}\\\gain{$+$14\%}}} & \multirow{3}{*}{\shortstack{\rk{rankCcol}{44.9}\\\gain{$+$4\%}}} & \multirow{3}{*}{\shortstack{\rk{rankBcol}{47.5}\\\gain{$+$10\%}}} & \multirow{3}{*}{\shortstack{\rkn{41.8}\\\loss{$-$3\%}}} & \multirow{3}{*}{\shortstack[l]{NVIDIA~\cite{yoon2020novel}\\{\scriptsize\textit{Dynamic view synthesis}}}} & \multirow{3}{*}{PSNR\,$\uparrow$} & {\scriptsize SplineGS~\cite{park2025splinegs}} & \rk{rankCcol}{27.21} & \multirow{3}{*}{\shortstack{\rk{rankAcol}{28.03}\\\gain{$+$0.82\,dB}}} & \multirow{3}{*}{\shortstack{\rk{rankBcol}{27.60}\\\gain{$+$0.39\,dB}}} & \multirow{3}{*}{\shortstack{\rkn{27.13}\\\loss{$-$0.08\,dB}}} & \multirow{3}{*}{\shortstack{\rkn{26.29}\\\loss{$-$0.92\,dB}}}  \\
     &  & {\scriptsize CoTracker3~\cite{karaev2025cotracker3}} & \rkn{40.3} &  &  &  &  &  &  & {\scriptsize DynPoint~\cite{zhou2023dynpoint}} & \rkn{26.53} &  &  &  &   \\
    \gb  &  & {\scriptsize LocoTrack~\cite{cho2024local}} & \rkn{39.2} &  &  &  &  &  &  & {\scriptsize MoSca~\cite{lei2025mosca}} & \rkn{26.51} &  &  &  &   \\
    \arrayrulecolor{black!28}\hline
    \gt \multirow{3}{*}{\shortstack[l]{EgoXtreme~\cite{yoon2026egoxtreme}\\{\scriptsize boxes}\\{\scriptsize\textit{6D object pose}}}} & \multirow{3}{*}{ADD(-S)\,$\uparrow$} & {\scriptsize PicoPose$^\ast$~\cite{liu2025picopose}} & \rkn{61.3} & \multirow{3}{*}{\shortstack{\rk{rankAcol}{79.2}\\\gain{$+$29\%}}} & \multirow{3}{*}{\shortstack{\rk{rankCcol}{73.6}\\\gain{$+$20\%}}} & \multirow{3}{*}{\shortstack{\rk{rankBcol}{75.9}\\\gain{$+$24\%}}} & \multirow{3}{*}{\shortstack{\rkn{59.9}\\\loss{$-$2\%}}} & \multirow{3}{*}{\shortstack[l]{Mip-NeRF 360~\cite{barron2022mip}\\{\scriptsize 12 views}\\{\scriptsize\textit{Static view synthesis}}}} & \multirow{3}{*}{PSNR\,$\uparrow$} & {\scriptsize StereoGS~\cite{yuan2026stereogs}} & \rkn{20.51} & \multirow{3}{*}{\shortstack{\rk{rankAcol}{21.66}\\\gain{$+$1.15\,dB}}} & \multirow{3}{*}{\shortstack{\rk{rankBcol}{21.61}\\\gain{$+$1.10\,dB}}} & \multirow{3}{*}{\shortstack{\rk{rankCcol}{20.96}\\\gain{$+$0.45\,dB}}} & \multirow{3}{*}{\shortstack{\rkn{19.51}\\\loss{$-$1.00\,dB}}}  \\
     &  & {\scriptsize MegaPose~\cite{labbe2022megapose}} & \rkn{56.1} &  &  &  &  &  &  & {\scriptsize DropGaussian~\cite{park2025dropgaussian}} & \rkn{19.74} &  &  &  &   \\
    \gb  &  & {\scriptsize GigaPose$^\ast$~\cite{nguyen2024gigapose}} & \rkn{40.1} &  &  &  &  &  &  & {\scriptsize 3D Gaussian Splatting~\cite{kerbl20233d}} & \rkn{18.84} &  &  &  &   \\
    \arrayrulecolor{black!28}\hline
    \gt \multirow{3}{*}{\shortstack[l]{EgoXtreme~\cite{yoon2026egoxtreme}\\{\scriptsize no boxes}\\{\scriptsize\textit{6D object pose}}}} & \multirow{3}{*}{ADD(-S)\,$\uparrow$} & {\scriptsize PicoPose$^\ast$~\cite{liu2025picopose}} & \rkn{34.4} & \multirow{3}{*}{\shortstack{\rk{rankAcol}{70.8}\\\gain{$+$106\%}}} & \multirow{3}{*}{\shortstack{\rk{rankBcol}{65.1}\\\gain{$+$89\%}}} & \multirow{3}{*}{\shortstack{\rk{rankBcol}{65.1}\\\gain{$+$89\%}}} & \multirow{3}{*}{\shortstack{\rk{rankCcol}{44.3}\\\gain{$+$29\%}}} & \multirow{3}{*}{\shortstack[l]{Mip-NeRF 360~\cite{barron2022mip}\\{\scriptsize 24 views}\\{\scriptsize\textit{Static view synthesis}}}} & \multirow{3}{*}{PSNR\,$\uparrow$} & {\scriptsize StereoGS~\cite{yuan2026stereogs}} & \rkn{24.25} & \multirow{3}{*}{\shortstack{\rk{rankAcol}{25.22}\\\gain{$+$0.97\,dB}}} & \multirow{3}{*}{\shortstack{\rk{rankBcol}{25.17}\\\gain{$+$0.92\,dB}}} & \multirow{3}{*}{\shortstack{\rk{rankCcol}{24.77}\\\gain{$+$0.52\,dB}}} & \multirow{3}{*}{\shortstack{\rkn{22.81}\\\loss{$-$1.44\,dB}}}  \\
     &  & {\scriptsize FoundPose$^\ast$~\cite{ornek2024foundpose}} & \rkn{27.8} &  &  &  &  &  &  & {\scriptsize DropGaussian~\cite{park2025dropgaussian}} & \rkn{24.13} &  &  &  &   \\
    \gb  &  & {\scriptsize MegaPose~\cite{labbe2022megapose}} & \rkn{26.9} &  &  &  &  &  &  & {\scriptsize LoopSparseGS~\cite{bao2025loopsparsegs}} & \rkn{24.09} &  &  &  &   \\
    \noalign{\hrule height 0.8pt}
  \end{tabular}}
  \arrayrulecolor{black}
\end{table*}

%% file: sec/4_experiments.tex
\section{Experiments}
\label{sec:experiments}

We evaluate agentic geometric perception on 12 tasks, which cover 13 benchmarks.
The tasks span camera geometry, point tracking, object and human pose, dense prediction, and view synthesis.
All tasks share the same agent and harness, and they differ only in the task description and task I/O helpers.

\subsection{Benchmarks and metrics}
\label{sec:exp_tasks}

We deliberately choose benchmarks on which existing methods remain far from saturated, as such benchmarks are most likely to expose the failure modes of a fixed inference procedure.
Because every sample requires a full agent session, large benchmarks are evaluated on a subset, which consists of the first samples after shuffling with a fixed random seed of 0.
All existing methods and agents are scored on the same samples with the official metrics.
\cref{tab:main} lists the main metric of each benchmark, and the protocols and the other metrics are given in the appendix.

\paragrapht{Camera geometry.}
We use image pairs without visual overlap from MegaUnScene~\cite{zhang2026emergent} for relative rotation, videos with a changing focal length from InFlux~\cite{liang2026influx,liang2026influxpp} for camera intrinsics, and the validation split of Princeton365~\cite{kayan2025princeton365} for visual odometry.

\input{sec/tables/tab_tools}
\paragrapht{Point tracking.}
We use TAPVid-3D minival~\cite{koppula2024tapvid} in 3D, and EgoPoints~\cite{darkhalil2025egopoints} and the MOSE part of ITTO~\cite{demler2026tracker} in 2D.

\paragrapht{Objects and humans.}
For 6D object pose, we use EgoXtreme~\cite{yoon2026egoxtreme} with CAD models, with and without the 2D boxes of the target instances.
For world-grounded human motion, we use EMDB-2~\cite{kaufmann2023emdb}.

\paragrapht{Dense prediction.}
We use HAMMER~\cite{jung2023importance} and DIODE~\cite{vasiljevic2019diode} for single-view metric depth without camera intrinsics.
For stereo matching and optical flow, we use LayeredFlow~\cite{wen2024layeredflow}, which depicts transparent and reflective objects.

\paragrapht{View synthesis.}
We use NVIDIA Dynamic Scenes~\cite{yoon2020novel} with the protocol of DynNeRF~\cite{gao2021dynamic}, and Mip-NeRF 360~\cite{barron2022mip} with 12 or 24 input photographs and the protocol of FSGS~\cite{zhu2024fsgs}.

\input{sec/tables/tab_gain_distribution}

\subsection{Implementation details}
\label{sec:exp_impl}

We evaluate four coding agents, namely Codex with GPT-6 Astra, Claude Code with Claude Opus 5.5, the Antigravity CLI with Gemini 4 Argon, and Kimi Code with Kimi K3.1. Each agent runs at its highest reasoning effort.
\Cref{tab:tools} lists the perception models that the agent is given as tools.
In addition, the container provides a headless renderer, COLMAP, and standard scientific Python libraries.
Each sample is processed in a container with a single H100 GPU, 14 CPU cores, and 150\,GB of memory, without internet access and with the web search of the agent disabled.
The hard time limit is 60 minutes for image and image-pair tasks, 90 minutes for video tasks, and three hours for human motion and view synthesis.
A session that reaches the limit is stopped, and the output that it has written by then is scored.

\subsection{Main results}
\label{sec:exp_main}

\Cref{tab:main} compares the agents with the strongest existing methods on the main metric of every benchmark, and the complete results are reported in the appendix.
With GPT-6 Astra, the agent is more accurate than the strongest existing method in 15 of the 16 settings of the table and less accurate on HAMMER, and with Claude Opus 5.5 it is more accurate in all 16.
With Gemini 4 Argon, it is more accurate in 14 settings and less accurate on HAMMER and NVIDIA Dynamic Scenes.
In contrast, the open-weight Kimi K3.1 surpasses the strongest existing method in only 5 of 16 settings, indicating that effective search over inference programs depends on the reasoning capability of the underlying model.
However, the improvement does not extend to every task.
The gain is smallest on single-view metric depth, where the agent is only marginally better than the strongest existing method on DIODE and less accurate on HAMMER with GPT-6 Astra.
A single image without intrinsics provides few independent signals against which a hypothesis can be verified, which limits the benefit of the search.
\input{sec/tables/tab_ablation_tools}

%% file: sec/tables/tab_tools.tex
\begin{table}[t]
  \centering
  \caption{\textbf{Existing methods provided to the agent as tools.}
    The same models are provided for every task, except SEA-RAFT$^\dagger$, which is provided for optical flow only.}
  \label{tab:tools}
  \small
  \setlength{\tabcolsep}{4pt}
  \resizebox{\linewidth}{!}{%
  \begin{tabular}{@{}ll|ll@{}}
    \toprule
    Model & Type & Model & Type \\
    \midrule
    VGGT-$\Omega$~\cite{wang2026vggt} & Multi-view reconstruction & FoundationStereo~\cite{wen2025foundationstereo} & Stereo matching \\
    MoGe-3~\cite{kong2026fine} & Monocular geometry & SEA-RAFT~\cite{wang2024sea}$^\dagger$ & Optical flow \\
    GeoCalib~\cite{veicht2024geocalib} & Camera calibration & LightGlue~\cite{lindenberger2023lightglue} & Feature matching \\
    DPV-SLAM~\cite{lipson2024deep} & Visual SLAM & SAM 3~\cite{carion2026sam} & Segmentation \\
    CoTracker3~\cite{karaev2025cotracker3} & Point tracking & SAM 3D Body~\cite{yang2026sam} & Human body mesh \\
    AllTracker~\cite{harley2025alltracker} & Point tracking & MediaPipe~\cite{lugaresi2019mediapipe} & Hand landmarks \\
    \bottomrule
  \end{tabular}}
\end{table}

%% file: sec/tables/tab_gain_distribution.tex
\begin{table}[t]
  \centering
  \caption{\textbf{Comparison with an oracle selection among existing methods and with a fixed program.}
    Oracle selects, for every sample with the ground truth, the most accurate of the three strongest existing methods of \cref{tab:main} with per-sample scores.
    Fixed program is a pipeline that the same agent writes for a task from at most ten inputs with ground truth and that is then applied unchanged to inputs it was not written from, without access to a language model. Two such programs are written per task and their combined result is reported.
    Benchmarks and metrics follow \cref{tab:main}.
    $^\S$The strongest existing method with per-scene scores, DropGaussian evaluated by us.
    }
  \label{tab:gain_distribution}
  \footnotesize
  \setlength{\tabcolsep}{5pt}
  \resizebox{\ifdim\width>\linewidth \linewidth\else\width\fi}{!}{%
  \begin{tabular}{@{}l c cccc@{}}
    \toprule
    Task & & Prior best & Oracle & Fixed program & Agent \\
    \midrule
    Relative rotation & $\downarrow$ & 11.99 & \rankA{7.13} & 13.37 & \rankB{7.78} \\
    Camera intrinsics & $\uparrow$ & 41.3 & \rankB{47.9} & 47.2 & \rankA{68.3} \\
    Visual odometry & $\downarrow$ & 22.8 & \rankB{19.1} & 20.2 & \rankA{13.5} \\
    3D point tracking & $\uparrow$ & 26.4 & \rankB{29.0} & 25.3 & \rankA{36.0} \\
    2D point tracking (EgoPoints) & $\uparrow$ & 58.9 & 61.7 & \rankB{62.1} & \rankA{69.6} \\
    2D point tracking (ITTO) & $\uparrow$ & 43.0 & 44.0 & \rankB{45.3} & \rankA{49.2} \\
    6D object pose (boxes) & $\uparrow$ & 61.3 & \rankB{69.3} & 65.3 & \rankA{79.2} \\
    6D object pose (no boxes) & $\uparrow$ & 34.4 & 39.2 & \rankB{53.8} & \rankA{70.8} \\
    Metric depth (HAMMER) & $\uparrow$ & \rankB{71.4} & \rankA{86.4} & 51.2 & 68.6 \\
    Metric depth (DIODE) & $\uparrow$ & 74.8 & \rankA{90.9} & \rankB{83.1} & 76.6 \\
    Stereo matching & $\downarrow$ & 4.29 & 3.40 & \rankB{3.19} & \rankA{0.87} \\
    Optical flow & $\downarrow$ & 12.77 & \rankB{10.50} & 12.58 & \rankA{2.21} \\
    Dynamic view synthesis & $\uparrow$ & 27.21 & \rankB{27.22} & 26.75 & \rankA{28.03} \\
    Static view synthesis (12 views)$^\S$ & $\uparrow$ & 19.49 & 19.49 & \rankB{21.58} & \rankA{21.66} \\
    Static view synthesis (24 views)$^\S$ & $\uparrow$ & 24.02 & 24.02 & \rankA{25.32} & \rankB{25.22} \\
    \bottomrule
  \end{tabular}}
\end{table}

%% file: sec/tables/tab_ablation_tools.tex
\begin{table}[t]
  \centering
  \caption{\textbf{Effect of the learned perception models given to the agent as tools.}
    Direct is GPT-6 Astra predicting the output without tools or code execution, evaluated on the benchmarks whose input fits into one request and whose output is short enough to be written as text.
    The last two columns are the agent, GPT-6 Astra with Codex, without and with the learned models as tools.
    Without them, the agent remains more accurate than the strongest existing method on every benchmark except EMDB-2 and Mip-NeRF 360.
    }
  \label{tab:ablation_tools}
  \footnotesize
  \setlength{\tabcolsep}{5pt}
  \resizebox{\ifdim\width>\linewidth \linewidth\else\width\fi}{!}{%
  \begin{tabular}{@{}l c c c cc@{}}
    \toprule
    & & & & \multicolumn{2}{c}{Model tools} \\
    \cmidrule(l){5-6}
    Task & & Prior best & Direct & w/o & with \\
    \midrule
    Relative rotation & $\downarrow$ & 11.99 & 12.89 & \rankB{8.78} & \rankA{7.78} \\
    Camera intrinsics & $\uparrow$ & 41.3 & 23.9 & \rankB{66.1} & \rankA{68.3} \\
    Visual odometry & $\downarrow$ & 22.8 & -- & \rankB{14.7} & \rankA{13.5} \\
    3D point tracking & $\uparrow$ & 26.4 & 11.9 & \rankB{29.8} & \rankA{36.0} \\
    2D point tracking (EgoPoints) & $\uparrow$ & 58.9 & 44.4 & \rankB{62.4} & \rankA{69.6} \\
    2D point tracking (ITTO) & $\uparrow$ & 43.0 & 25.1 & \rankB{44.0} & \rankA{49.2} \\
    6D object pose (boxes) & $\uparrow$ & 61.3 & 59.9 & \rankB{75.5} & \rankA{79.2} \\
    6D object pose (no boxes) & $\uparrow$ & 34.4 & 46.7 & \rankB{65.1} & \rankA{70.8} \\
    Human motion & $\downarrow$ & \rankB{171.6} & -- & 401.8 & \rankA{132.4} \\
    Metric depth (HAMMER) & $\uparrow$ & \rankB{71.4} & -- & \rankA{75.1} & 68.6 \\
    Metric depth (DIODE) & $\uparrow$ & 74.8 & -- & \rankB{75.5} & \rankA{76.6} \\
    Stereo matching & $\downarrow$ & 4.29 & -- & \rankB{1.56} & \rankA{0.87} \\
    Optical flow & $\downarrow$ & 12.77 & -- & \rankA{2.10} & \rankB{2.21} \\
    Dynamic view synthesis & $\uparrow$ & 27.21 & -- & \rankB{27.39} & \rankA{28.03} \\
    Static view synthesis (12 views) & $\uparrow$ & \rankB{20.51} & -- & 19.96 & \rankA{21.66} \\
    Static view synthesis (24 views) & $\uparrow$ & \rankB{24.25} & -- & 24.16 & \rankA{25.22} \\
    \bottomrule
  \end{tabular}}
\end{table}

%% file: sec/5_analysis_luke.tex
\section{Analysis}
\label{sec:analysis}

In this section, we examine whether agentic inference outperforms fixed inference procedures, why it works, what enables it, and what its inference strategies suggest about geometric perception.
Unless noted otherwise, the analysis concerns GPT-6 Astra with Codex.

\input{sec/figures/fig_hard}

\finding{Agentic inference outperforms both the best existing method chosen for each input and a fixed program written by the agent.}{}\label{finding:best}

The improvement could simply reflect the agent recognizing which existing method suits an input.
We therefore compare it with oracles that select among existing methods using ground truth.
An oracle selecting the best of the three strongest existing methods of \cref{tab:main} for every sample remains less accurate than the agent on 12 of 15 settings (\cref{tab:gain_distribution}).
In a stricter per-sample comparison with all evaluated methods (\cref{fig:hard}), the agent is more accurate than every existing method on nearly half of the samples, including 57\% of those that are hardest for existing methods.
The improvement is particularly large on stereo matching and optical flow, where even the oracle gains little over the strongest single method.
This suggests that existing methods tend to fail on the same inputs, and that the agent's improvement cannot be explained by selecting among their predictions alone.

Another possibility is that the agent simply constructs a stronger fixed pipeline for each task by combining the available tools, without needing to adapt to each input.
To test this, we let the same agent write a single program per task from at most ten inputs with ground truth, and apply this frozen program unchanged to unseen inputs without access to a language model (\cref{tab:gain_distribution}).
While this fixed program surpasses the strongest existing method in 11 of 15 settings, per-sample agentic inference outperforms it in 13 of 15.
The fixed program matches the agent within 0.1\,dB on static view synthesis and exceeds it on DIODE metric depth, where labeled design inputs allow it to calibrate dataset-level focal length and scale.
On tasks whose failure modes vary across inputs, such as optical flow, stereo matching, camera intrinsics, and 6D object pose, per-sample inference improves substantially over the fixed program.
Thus, while combining tools into a fixed pipeline captures part of the gain, the full improvement requires adapting the inference procedure to each input.

\finding{The agent adapts the evidence used for inference, but its success depends on whether that evidence can identify errors.}{}\label{finding}

Four sessions (\cref{fig:cases}) illustrate how the agent adapts its inference process to handle inputs that are especially challenging for existing methods.
In each case, the visual evidence typically used by existing methods is absent, obscured, or misleading.
Rather than following a fixed inference procedure, the agent adapts how it processes the input and what information it uses.
For example, it exploits the frame edges that hold glass, reasons from the structure of buildings, or brightens an image and projects the given mesh onto it to verify an object pose.
These adaptations provide evidence that existing methods may overlook, allowing the agent to solve inputs on which they fail.

\input{sec/figures/fig_helpharm}

Yet obtaining additional evidence does not always mean the agent can determine whether a prediction is correct.
To investigate when the agent makes beneficial corrections, we compare its predictions with the outputs of its provided tools, measuring separately how much error it removes and introduces (\cref{fig:helpharm}).
On 6 of 10 benchmarks, the agent modifies nearly every prediction while introducing almost no additional error.
On the remaining 4, covering relative rotation, visual odometry, and metric depth, it removes substantial error but also degrades other predictions.
Three of them are the settings on which the agent falls below the oracle (\cref{tab:gain_distribution}).
In stereo matching and optical flow, the agent makes larger corrections when the tool is inaccurate and smaller ones when it is accurate.
In contrast, for metric depth, the agent rescales predictions even when their original scale is correct, improving some samples while degrading others.
A single image provides limited evidence of absolute scale, making it difficult to determine whether rescaling is necessary.
Together, these observations suggest that the success of agentic inference depends not only on obtaining useful evidence, but also on using it to recognize errors and determine when corrections are needed.

\input{sec/tables/tab_ablation_effort}

\finding{Searching over inference programs improves accuracy even without learned vision models, while specialized tools provide further gains.}{}\label{finding}

We next examine which components of agentic inference contribute to its improvement.
\Cref{tab:ablation_tools} separates the contributions of program search and specialized vision tools.
When GPT-6 Astra predicts the output directly, without tools or code execution, it is less accurate than the strongest existing method on 6 of 7 settings and less accurate than the agent on all of them.
In contrast, even when all learned perception models are removed, the agent outperforms the strongest existing method on nearly every benchmark.
Providing specialized vision models as tools improves accuracy further, particularly on tasks such as human motion estimation, where removing the human body model increases error severalfold.
\Cref{tab:ablation_effort} additionally shows that increasing the language model's reasoning effort improves accuracy on most benchmarks, although the agent still outperforms the strongest existing method on nearly all benchmarks at the lowest effort.
These results suggest that the gains arise not simply from the capabilities of the language model or the vision tools in isolation, but from the agent's ability to construct inference procedures that use available computation and tools effectively.

\finding{The programs constructed by the agent reveal information sources and geometric operations that may guide future method design.}{}\label{finding}

To understand what kinds of inference procedures the agent discovers, we identify the models it calls and the techniques executed in the code of all sessions (\cref{fig:composition}).
On every benchmark, the agent calls models beyond the one provided for the task, often drawing on models developed for different tasks.
For example, it uses a calibration model in nearly all sessions of relative rotation and metric depth, a stereo matching model in all sessions of static view synthesis, a point tracker in more than half of the sessions of optical flow, and a hand landmark model in most sessions of point tracking in egocentric videos.
The agent also connects these predictions through classical geometry that it implements itself.
Every session of visual odometry includes bundle adjustment, robust estimation, and PnP, while nearly every session of object pose estimation renders the object for comparison with the image.

\input{sec/figures/fig_composition}

These patterns suggest that the boundaries between geometric perception tasks may be less important for inference than their task-specific formulations imply.
Although each benchmark evaluates a particular output, the agent often constructs it using information produced by models trained for other tasks, connected through geometric constraints.
For example, camera calibration contributes to relative rotation and metric depth, while point tracking provides information for optical flow.
This suggests that geometric perception tasks may benefit from shared intermediate predictions and geometric reasoning, rather than being approached exclusively through isolated task-specific models.
By revealing recurring combinations of information sources and geometric operations, the agent's programs may guide the design of future geometric perception methods, suggesting both what information to incorporate and how to use it.

%% file: sec/figures/fig_hard.tex
\begin{figure}[t]
  \centering
  \includegraphics[width=\columnwidth]{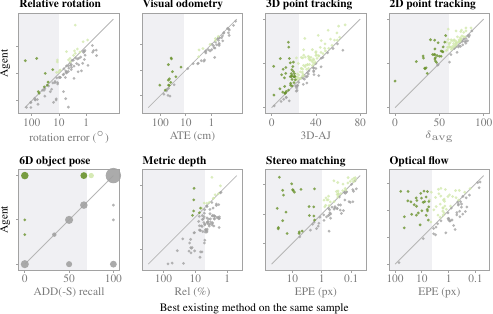}
  \caption{\textbf{The agent against the best existing method on every sample.}
    Each dot is one sample, placed by the best score over all existing methods, selected with the ground truth, and by the score of the agent, so that right and up are better.
    Green dots are samples on which the agent is more accurate than every existing method, drawn darker within the shaded range, which holds the 30\% of the samples of a benchmark that are hardest for existing methods, and more where scores are tied.
    All benchmarks are shown in the appendix.}
  \label{fig:hard}
\end{figure}

%% file: sec/figures/fig_helpharm.tex
\begin{figure}[t]
  \centering
  \includegraphics[width=\columnwidth]{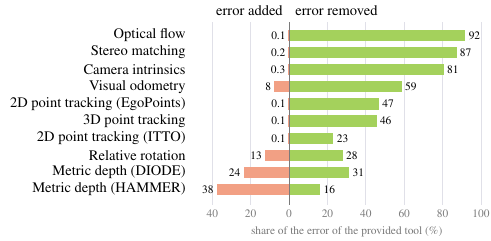}
  \caption{\textbf{Error that the agent removes from and adds to the outputs of the provided tool.}
    Green bars sum the error reduction over the samples on which the agent is more accurate than the tool, and red bars sum the error increase over the others, relative to the summed error of the tool.
    }
  \label{fig:helpharm}
\end{figure}

%% file: sec/tables/tab_ablation_effort.tex
\begin{table}[t]
  \centering
  \caption{\textbf{Effect of reasoning effort.}
    We run the agent (GPT-6 Astra with Codex) at low, medium, and maximum reasoning effort.
    Session time is the median over all samples in each benchmark.
    }
  \label{tab:ablation_effort}
  \footnotesize
  \setlength{\tabcolsep}{5pt}
  \resizebox{\ifdim\width>\linewidth \linewidth\else\width\fi}{!}{%
  \newcommand{\gt}{\rule{0pt}{2.6ex}}
  \newcommand{\gb}{\rule[-1.1ex]{0pt}{0pt}}
  \begin{tabular}{@{}l c c ccc !{\color{black!45}\vrule width 0.5pt} ccc@{}}
    \noalign{\hrule height 0.8pt}
    \gt & & & \multicolumn{3}{c!{\color{black!45}\vrule width 0.5pt}}{Accuracy} & \multicolumn{3}{c}{Median session (min)} \\
    \arrayrulecolor{black!28}\cline{4-9}\arrayrulecolor{black}
    \gt\gb Task & & Prior best & Low & Med. & Highest & Low & Med. & Highest \\
    \noalign{\hrule height 0.5pt}
    \gt Relative rotation & $\downarrow$ & 11.99 & \rankC{10.54} & \rankB{8.60} & \rankA{7.78} & 1.7 & 3.2 & 7.4 \\
    Camera intrinsics & $\uparrow$ & 41.3 & \rankC{56.6} & \rankB{64.2} & \rankA{68.3} & 14 & 24 & 43 \\
    Visual odometry & $\downarrow$ & 22.8 & \rankB{14.0} & \rankC{15.4} & \rankA{13.5} & 21 & 24 & 35 \\
    3D point tracking & $\uparrow$ & 26.4 & \rankC{28.1} & \rankB{33.4} & \rankA{36.0} & 5.4 & 14 & 26 \\
    2D point tracking (EgoPoints) & $\uparrow$ & 58.9 & \rankC{66.1} & \rankB{68.5} & \rankA{69.6} & 3.9 & 6.7 & 14 \\
    2D point tracking (ITTO) & $\uparrow$ & 43.0 & \rankC{45.4} & \rankB{46.4} & \rankA{49.2} & 2.2 & 6.5 & 16 \\
    6D object pose (boxes) & $\uparrow$ & 61.3 & \rankB{76.4} & \rankC{75.5} & \rankA{79.2} & 5.5 & 12 & 21 \\
    6D object pose (no boxes) & $\uparrow$ & 34.4 & \rankC{61.8} & \rankB{67.0} & \rankA{70.8} & 7.1 & 15 & 26 \\
    Human motion & $\downarrow$ & 171.6 & \rankC{169.9} & \rankB{133.8} & \rankA{132.4} & 19 & 19 & 24 \\
    Metric depth (HAMMER) & $\uparrow$ & \rankA{71.4} & \rankC{64.6} & 62.7 & \rankB{68.6} & 1.3 & 2.5 & 9.2 \\
    Metric depth (DIODE) & $\uparrow$ & 74.8 & \rankB{79.9} & \rankA{81.0} & \rankC{76.6} & 1.5 & 2.5 & 8.2 \\
    Stereo matching & $\downarrow$ & 4.29 & \rankC{1.82} & \rankB{1.67} & \rankA{0.87} & 1.6 & 3.7 & 11 \\
    Optical flow & $\downarrow$ & 12.77 & \rankC{5.29} & \rankB{2.53} & \rankA{2.21} & 2.6 & 7.8 & 18 \\
    Dynamic view synthesis & $\uparrow$ & 27.21 & \rankC{27.30} & \rankB{27.83} & \rankA{28.03} & 6.3 & 11 & 17 \\
    Static view synthesis (12 views) & $\uparrow$ & 20.51 & \rankC{21.23} & \rankB{21.61} & \rankA{21.66} & 19 & 24 & 25 \\
    \gb Static view synthesis (24 views) & $\uparrow$ & 24.25 & \rankC{24.92} & \rankA{25.23} & \rankB{25.22} & 20 & 31 & 33 \\
    \noalign{\hrule height 0.8pt}
  \end{tabular}}
\end{table}

%% file: sec/figures/fig_composition.tex
\begin{figure}[t]
  \centering
  \includegraphics[width=\linewidth]{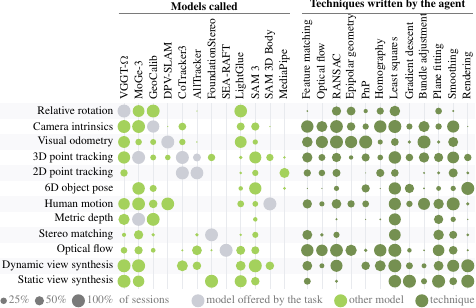}
  \caption{\textbf{Models called and techniques written by the agent.}
    The area of a dot is the share of sessions of a task in which a model is called (left) or a technique is implemented in the code of the agent (right).
    Gray dots mark the models exposed in the default baseline helper of the task.
    }
  \label{fig:composition}
\end{figure}

%% file: sec/6_conclusion.tex
\section{Conclusion}
\label{sec:conclusion}

We have introduced agentic geometric perception, a formulation that uses test-time computation to search over programs for each input rather than following a fixed procedure.
A minimal instantiation with off-the-shelf coding agents in a shared harness, without task-specific training, outperforms the strongest existing methods in 15 of 16 settings across 12 tasks, by up to 5.8$\times$, and surpasses a per-sample oracle in 12 of 15.
Our analysis indicates that these gains stem not from selecting among existing outputs or querying a model directly, but from programs that seek alternative evidence and verify hypotheses when standard assumptions fail, provided signals exist to identify errors.

\section*{Acknowledgments}
We are deeply grateful to Johan Bjorck, Yulong Cao, Jaesung Choe, Zhiqi Li, and Zhiding Yu for their valuable discussions, insightful feedback, and generous support throughout this work.

%% file: sec/X_suppl.tex
\maketitlesupplementary

This appendix provides the details of the agent setup (\cref{sec:suppl_setup}), describes the protocol of every benchmark (\cref{sec:suppl_protocols}), provides additional analysis (\cref{sec:suppl_analysis}), presents further case studies (\cref{sec:suppl_cases}), reports the complete results of every benchmark (\cref{sec:suppl_results}), and discusses broader implications and directions for future work (\cref{sec:suppl_future}).

\section{Agent Setup}
\label{sec:suppl_setup}

We describe the agent harness in detail, covering the task description, the available tools, the session protocol, and the safeguards against ground-truth leakage.

\input{sec/figures/fig_prompt}

\paragrapht{Task description.}
Each task has one description of 800 to 1,350 words, which is placed in the working directory of the container as a Markdown file.
The description is the same for every sample of a task and for all agents.
\Cref{fig:prompt} reproduces the description of relative rotation.
The descriptions of all tasks have the same parts, which are the inputs, the required output with its format and conventions, the tools, and the rules.
The rules ask the agent not to obtain the ground truth and state the time limit.
The description also asks for a short report of the steps taken and the evidence relied on, from which the texts of the case studies in \cref{sec:suppl_cases} are derived.
The session starts with a single message that asks the agent to read the description and to finish with a valid output.

\paragrapht{Tools.}
The part of the description on tools consists of a task-specific list and a list that is shared by all tasks.
The task-specific list contains helper modules that read the input, write and validate the output, and produce visualizations.
For six tasks, it also contains a default pipeline that writes a valid output with existing methods (\cref{tab:task_tools}), which the agent may use, modify, or ignore.
The shared list contains the models of \cref{tab:tools}, each with one sentence on its outputs and its approximate runtime, followed by the installed libraries and command-line tools.
The weights and the source code of the models are stored in the container.

\input{sec/tables/tab_task_tools}

\paragrapht{Session.}
Each agent runs in a non-interactive session at its highest reasoning effort.
The container is terminated at the time limit of the task, which is 60, 90, or 180 minutes (\cref{tab:task_tools}), and the output that is on disk at that time is scored.
When the agent attempts to end the session without an output that passes the validator, the harness replies with a request for a valid output, at most four times per session.
We send no other message during a session.
A sample without a valid output is scored as a failure, for example with an error of $180^\circ$ in relative rotation.

\paragrapht{Access to the ground truth.}
The ground truth is not mounted in the container, and the output is scored outside the container after the session has ended.
The network of the container reaches only the endpoint of the language model used by the agent harness, so that neither the benchmark data nor published results can be downloaded.
In addition, the agent cannot call the language model directly from the code or commands it executes.

\section{Benchmark Protocols}
\label{sec:suppl_protocols}

For each task, we state the samples that are used, the given inputs, and the main metric.
Whenever a benchmark is evaluated on a subset, it is randomly sampled with the same procedure, by shuffling the split with a fixed random seed of 0 and taking the first samples.
Unless marked otherwise in the tables, we run every existing method with its official code and released checkpoint on the same samples as the agent.

\paragrapht{Relative rotation.}
We use the 100 image pairs without visual overlap of UnScenePairs-t in MegaUnScene~\cite{zhang2026emergent}.
The metric is the median rotation error (MRE), the median geodesic error of the estimated rotation.

\paragrapht{Camera intrinsics.}
We use 100 validation videos of InFlux, 50 of the original benchmark~\cite{liang2026influx} and 50 of the real videos of InFlux++~\cite{liang2026influxpp}, in which the focal length changes over time and must be estimated for every frame.
The metric is the percentage of frames whose focal length is within 10\% of the ground truth ($f_x$ recall), and 84\% of the frames belong to InFlux++.
The numbers are not comparable with those of the test server.

\paragrapht{Visual odometry.}
We use the validation split of Princeton365~\cite{kayan2025princeton365}, which consists of handheld 4K videos with known intrinsics.
The metric is the absolute trajectory error (ATE)~\cite{sturm2012benchmark}, the RMSE of the camera positions after a similarity alignment to the ground truth, averaged over the sequences as in prior work~\cite{teed2021droid,teed2023deep}.
Poses that a method does not estimate are interpolated from the neighboring poses, following the ETH3D SLAM benchmark~\cite{schops2019bad}.

\paragrapht{3D point tracking.}
We use the 150 videos of TAPVid-3D minival~\cite{koppula2024tapvid} with median scaling, in which the query points and the camera intrinsics are given.
The metric is the 3D average Jaccard (3D-AJ).

\paragrapht{2D point tracking.}
We use 100 of the 517 sequences of EgoPoints~\cite{darkhalil2025egopoints} and the 44 videos of the MOSE part of ITTO~\cite{demler2026tracker}, with the query points given in the first visible frame.
The metrics are the position accuracy $\delta_{avg}$ on EgoPoints and the average Jaccard (AJ) on ITTO.

\paragrapht{6D object pose.}
We use 100 images from the validation split of EgoXtreme~\cite{yoon2026egoxtreme}, since the ground truth of the test split is not public.
The images are undistorted, and ten are drawn from each of the ten combinations of scenario, lighting, and smoke defined by the benchmark.
The targets are the 212 object instances that cover at least 1024 pixels and have at least half of the object inside the image.
The CAD models of the objects and the camera intrinsics are given.
The 2D boxes of the target instances are either given, as in the main protocol of the benchmark, or replaced by only the identities and counts of the target objects, in which case the existing methods take the detections of CNOS~\cite{nguyen2023cnos}, as in the end-to-end evaluation of the benchmark.
The existing methods are the three pipelines evaluated by the benchmark, namely FoundPose~\cite{ornek2024foundpose} and GigaPose~\cite{nguyen2024gigapose} followed by the MegaPose~\cite{labbe2022megapose} refiner and PicoPose~\cite{liu2025picopose}, together with MegaPose and with PicoPose followed by the MegaPose refiner.
The metric is the recall of ADD(-S) at 0.3 of the object diameter, the threshold of the end-to-end evaluation of the benchmark, and the results for each condition are given in \cref{tab:objpose_cond}.

\paragrapht{Human motion.}
We use the 25 sequences of EMDB-2~\cite{kaufmann2023emdb} and follow the protocol of GVHMR~\cite{shen2024world}.
The person box of each frame and the camera intrinsics are given, whereas the camera motion is not, and existing methods that use the ground-truth camera motion or a gyroscope are excluded.
The metric is the joint error in world coordinates (W-MPJPE).

\paragrapht{Metric depth.}
We use 100 images each from HAMMER~\cite{jung2023importance} and DIODE~\cite{vasiljevic2019diode}, evaluated without camera intrinsics and without scale or shift alignment.
The metric is $\delta_1$, the percentage of pixels whose depth is within a factor of 1.25 of the ground truth.

\paragrapht{Stereo matching and optical flow.}
We use 100 rectified validation pairs of LayeredFlow~\cite{wen2024layeredflow} for stereo matching and pairs of frames from 100 validation scenes for optical flow, both of which depict transparent and reflective objects.
The metric is the end-point error (EPE) of the disparity and of the flow at the annotated first-surface points.

\paragrapht{Dynamic view synthesis.}
We use the seven scenes of NVIDIA Dynamic Scenes~\cite{yoon2020novel} with the protocol of DynNeRF~\cite{gao2021dynamic}.
The input is a monocular video of twelve frames with its camera parameters, and the view of its first frame must be rendered at all twelve time steps.
The metric is the PSNR with respect to the held-out images.
Each agent is run once per scene.

\paragrapht{Static view synthesis.}
We use the seven scenes of Mip-NeRF 360~\cite{barron2022mip} with the protocol of FSGS~\cite{zhu2024fsgs}.
The input is 12 or 24 photographs of a static scene with their camera parameters, and the held-out photographs must be rendered at one eighth of their resolution.
The metric is the PSNR with respect to the held-out photographs, and each agent is run once per scene and number of views.

\section{Additional Analysis}
\label{sec:suppl_analysis}

Unless noted otherwise, the following analysis evaluates our agent with GPT-6 Astra (Codex).

\input{sec/figures/fig_hard_full}
\input{sec/figures/fig_reach}
\input{sec/tables/tab_latency_full}

\paragrapht{Per-sample comparison on all benchmarks.}
\Cref{fig:hard_full} presents the per-sample comparison across all benchmarks.
For each benchmark, we include all evaluated baselines and checkpoints with available per-sample scores (4 to 63 per benchmark), excluding methods that rely on privileged inputs.
On every sample, we compare the agent against the best-performing baseline for that specific sample, which is strictly more favorable to the baselines than comparing against any single method.
Even under this criterion, the agent outperforms every baseline on 57\% of the hardest 30\% of samples (ranked by best baseline performance).
This advantage is insensitive to the cutoff, remaining between 51\% and 58\% as the hardest subset is varied from 20\% to 50\%.

\paragrapht{Beyond per-point and per-frame baseline oracles.}
Whereas \cref{fig:hard_full} compares against the best existing method per sample, \cref{fig:reach} evaluates an even stricter upper bound on existing methods at the point or frame level.
On stereo matching, optical flow, and camera intrinsics, we compute a \emph{range oracle} that chooses, at every annotated point or frame, the value closest to the ground truth within the range of all evaluated baseline predictions.
No selection or convex combination of existing models can surpass this bound, yet our agent, using only its standard tool set, reaches 0.87 vs.\ 2.98 EPE on stereo matching and 2.21 vs.\ 2.61 EPE on optical flow.
On camera intrinsics, the agent (68.3\% $f_x$ recall, vs.\ 41.3\% for the strongest baseline) remains below the range oracle (78.6\%), because the wide spread of scalar focal-length predictions across 14 calibration models makes the per-frame interval oracle much more permissive than on transparent-surface stereo and flow.

\paragrapht{Computational cost.}
Searching over inference programs incurs substantially higher computational cost than fixed feed-forward inference (\cref{tab:latency_full}), taking minutes to tens of minutes per sample compared to seconds for the strongest baselines on most tasks.
The gap is largest on single- or two-view dense prediction, where baselines perform a single forward pass, and smallest on view synthesis, where strong baselines already require minutes of per-scene optimization.
Rather than replacing fast feed-forward pipelines, agentic inference is complementary to them.
On routine inputs, existing feed-forward models remain the natural choice, whereas on difficult cases where fixed methods fail and accuracy outweighs latency, investing additional test-time compute provides a capability that current baselines cannot substitute.
In particular, this makes the framework well suited to offline pseudo-labeling on challenging data, providing high-accuracy supervision to train stronger feed-forward vision models.
At the same time, this overhead is unlikely to remain fixed.
The approach directly benefits from continued improvements in language model throughput and future work on cost-efficient search, and using the discovered inference recipes to improve base models via reinforcement learning could further reduce the computation needed at test time.

\section{Case Studies}
\label{sec:suppl_cases}

\Cref{fig:cases_s1,fig:cases_s2,fig:cases_s3,fig:cases_s4,fig:cases_s5} present 25 additional agent sessions spanning all benchmarks in the per-sample comparison.
The examples are drawn from samples that are hard for existing methods, and in each case the agent outperforms every baseline.

Across these examples, a consistent pattern emerges.
When the visual cues relied upon by fixed pipelines are absent or misleading, the agent actively gathers alternative, input-specific evidence.
When dynamic foreground content dominates the view, it restricts estimation to the static background, for example by masking a person carrying a reflective sheet in visual odometry or moving people during a zoom in camera intrinsics estimation.
When a tracked point is lost, it re-localizes the point in later frames, tracks within the object's segmentation mask, or recovers its trajectory from a fitted rigid-object pose.
When an object is heavily occluded by smoke or hands, it fits the 3D shape to the given bounding box or visible silhouettes using scene priors such as the gravity direction or a common supporting plane.
On transparent glass, it localizes surface-attached structures such as paper signs, seams, or frames, and fits the glass surface to them.
For metric depth, it resolves scale from objects of standard dimensions, and for degraded inputs, it explicitly accounts for the degradation before estimation, such as denoising night-time video frames using geometrically aligned neighbors.
None of these strategies are prescribed in the task description; instead, the agent adapts them to each input even within the same task.

\paragrapht{Failure cases.}
\Cref{fig:cases_fail} shows five failure cases in which the agent's final submission is less accurate than the initial output of the provided tool.
In each instance, the agent relies on a verification criterion that fails to reflect true accuracy.
In metric depth estimation, the agent selects a prediction with more orthogonal planes or re-runs the depth model with a correctly calibrated focal length; in both cases, scene geometry appears better aligned while the overall metric scale degrades.
In relative rotation, the agent trusts multiple pose-model runs that consistently converge to an incorrect layout, or aligns surface normals of non-corresponding walls.
In optical flow, a geometric model of a transparent bottle matches the object silhouettes accurately but misestimates its motion.
Together, these failures underscore that agentic search improves accuracy only to the extent that the gathered evidence can reliably distinguish correct hypotheses from incorrect ones.

\section{Complete Results}
\label{sec:suppl_results}

We report all evaluation metrics and the evaluated baselines across every benchmark, covering camera geometry (\cref{tab:megaunscene,tab:influx,tab:princeton365}), point tracking (\cref{tab:tapvid3d,tab:egopoints}), object and human pose (\cref{tab:objpose,tab:objpose_cond,tab:emdb2}), dense prediction (\cref{tab:mdepth,tab:layeredflow,tab:layeredflow_flow}), and view synthesis (\cref{tab:nvdyn,tab:snvs}).
Unless noted otherwise, the \colorbox{rankAcol}{first}, \colorbox{rankBcol}{second}, and \colorbox{rankCcol}{third} best results in each column are highlighted.

\section{Implications and Future Work}
\label{sec:suppl_future}

\paragrapht{Offline pseudo-labeling and distillation.}
Because agentic inference recovers accurate geometry on hard, in-the-wild inputs where fixed pipelines fail, such as transparent surfaces, severe occlusions, extreme viewpoint changes, and dynamic scenes, it is well suited to generating high-accuracy pseudo-labels offline.
Training or fine-tuning feed-forward vision models on these pseudo-labels, or distilling recurring inference recipes discovered by the agent into reusable pipelines, offers a direct way to transfer the accuracy gains of test-time program search into low-latency models.

\paragrapht{Improving perception agents via reinforcement learning.}
Our current instantiation uses off-the-shelf coding agents without task-specific training, and its accuracy varies markedly across base language models.
Training open-weight agents with reinforcement learning over geometric perception tasks and execution feedback could both narrow the gap to proprietary models and reduce the number of search iterations needed per sample, lowering test-time latency and token cost.

\paragrapht{Adaptive compute and stronger verification.}
Our analysis highlights two key bottlenecks.
First, allocating a full search budget to every input is unnecessary when fast feed-forward baselines already suffice on routine samples.
Hybrid systems that route easy inputs to feed-forward models and invoke agentic search only when uncertainty or consistency checks flag a likely failure would substantially reduce average cost.
Second, as illustrated by our failure cases and single-view metric depth results, program search is less effective when the agent cannot obtain evidence that reliably distinguishes accurate hypotheses from erroneous ones.
Developing calibrated verification signals, uncertainty estimators, and richer diagnostic tools is therefore an important direction for future work.

\paragrapht{Task-specific agentic perception.}
In this work, we intentionally keep the harness minimal and shared across all tasks, without task-specific prompt tuning, specialized toolboxes, or custom workflows, so that the results reflect the generality of the formulation.
Within each individual domain, however, there is substantial room to develop task-specific agentic systems equipped with domain-tailored tools, structured search spaces, and dedicated verifiers.
Such specialization could substantially improve both accuracy and runtime efficiency in target areas such as visual SLAM, 6D object pose estimation, point tracking, and view synthesis.

\paragrapht{Rethinking task boundaries in geometric perception.}
Across benchmarks, the agent routinely combines models built for different tasks through classical geometry, suggesting that isolated task-specific architectures underutilize complementary geometric cues.
Studying these discovered cross-task compositions may inform the design of more unified, modular perception systems that natively integrate multi-cue reasoning and geometric verification.
\clearpage

\input{sec/figures/fig_cases_supp}
\input{sec/figures/fig_cases_fail}
\clearpage

\makeatletter
\setlength{\@fptop}{0pt}\setlength{\@fpsep}{16pt}\setlength{\@fpbot}{0pt plus 1fil}
\setlength{\@dblfptop}{0pt}\setlength{\@dblfpsep}{16pt}\setlength{\@dblfpbot}{0pt plus 1fil}
\makeatother
\renewcommand{\floatpagefraction}{0.2}\renewcommand{\dblfloatpagefraction}{0.2}

\makeatletter
\renewenvironment{table}[1][]{\par\addvspace{16pt}\noindent\minipage{\columnwidth}\def\@captype{table}}{\endminipage\par}
\makeatother
\raggedbottom
\par\ifdefined\nolinenumbers\nolinenumbers\fi
\input{sec/tables/tab_megaunscene}
\input{sec/tables/tab_influx}
\input{sec/tables/tab_princeton365}
\input{sec/tables/tab_tapvid3d}
\input{sec/tables/tab_egopoints}
\input{sec/tables/tab_objpose}
\input{sec/tables/tab_objpose_cond}
\input{sec/tables/tab_emdb2}
\input{sec/tables/tab_mdepth}
\newpage
\input{sec/tables/tab_layeredflow}
\input{sec/tables/tab_layeredflow_flow}
\clearpage
\input{sec/tables/tab_nvdyn}
\input{sec/tables/tab_snvs}
\clearpage

%% file: sec/figures/fig_prompt.tex
\begin{figure*}[t]
  \centering
  \begin{minipage}[t]{0.495\textwidth}
\fontsize{6}{7}\selectfont
\begin{verbatim}
# Task: estimate the relative camera rotation between two photos

## Inputs

`/work` contains two photos of the same real-world place (both are
attached to this conversation):

- `image_1.jpg` -- taken by camera 1
- `image_2.jpg` -- taken by camera 2

They are Internet photos (different photographers, cameras, times,
lighting). The two views may overlap a lot, a little, or not at all.

## Output (required)

`/work/pose.txt` -- the 3x3 rotation matrix `R_rel` of camera 2
relative to camera 1: three lines, three space-separated numbers
each. Validate it with:

```
python3 -m megaunscene.check /work/pose.txt
```

Conventions:

- Cameras use the OpenCV frame: x right, y down, z forward (optical
  axis).
- With `R1`, `R2` the world-to-camera rotations, `R_rel = R2 @
  R1.T`. It maps a direction expressed in camera-1 coordinates into
  camera-2 coordinates.
- Example: if camera 2 stands at the same spot and turns right (yaw)
  by theta, then `R_rel = [[cos theta, 0, -sin theta], [0, 1, 0],
  [sin theta, 0, cos theta]]`.

A missing or invalid `pose.txt` counts as a failure. Also write a
short `/work/reasoning.md` (what you did, the evidence you relied
on, how confident you are).

## Tools

Helpers for this task, `import megaunscene` (in `/opt/xtools`, on
PYTHONPATH; the docstrings describe arguments and outputs):

`megaunscene.baseline`  VGGT-Omega `R_rel` of the two photos,
    written to `/work/pose.txt`  [seconds]
`megaunscene.render`  renders a point cloud (.npz with
    `world_points`, `colors`, or a .ply) from any OpenCV camera
    [seconds]
`megaunscene.check`  validates a submission

You have one H100 GPU (80 GB). Several GPU processes can run on it
at the same time (e.g. in the background), and time is limited, so
independent steps can run in parallel while you work on others.

Models (`/opt/xtools` is on PYTHONPATH; the docstrings describe
arguments and outputs; weights are in `/opt/weights/` and load
without a download):
\end{verbatim}
  \end{minipage}\hfill
  \begin{minipage}[t]{0.495\textwidth}
\fontsize{6}{7}\selectfont
\begin{verbatim}
`xmodels.vggt_omega`  VGGT-Omega: camera poses, intrinsics and depth
    (+ world points) for a set of images in one pass; depth is not
    metric; <= ~300 images per call  [10-60 s per call]
`xmodels.moge`  MoGe-3: per-image metric depth, normals,
    camera-frame points and field of view (given or estimated);
    `vitl` / `vitg`  [~0.3 s per image]
`xmodels.cotracker`  CoTracker3: 2D point tracks over a clip, both
    temporal directions, with visibility and confidence; `offline` /
    `online`  [10-60 s per clip]
`xmodels.alltracker`  AllTracker: 2D point tracks read from dense
    flow fields between a query frame and every other frame, with
    confidence  [seconds-minutes per clip]
`xmodels.dpvslam`  DPV-SLAM (DPVO + loop closure): camera trajectory
    of a video with known intrinsics, up to scale  [20-25 frames/s]
`xmodels.foundation_stereo`  FoundationStereo: disparity of a
    rectified stereo pair  [seconds]
`xmodels.sam3`  SAM 3: masks of every instance matching a text
    phrase, or the mask of the object at given points / in a given
    box  [~20 s per call + ~1 s per image]
`xmodels.sam3d_body`  SAM 3D Body: single-image 3D body of a person
    box with known intrinsics, as neutral SMPL in the camera frame
    [~1 min load, then ~0.4 s per person]
`xmodels.hands`  MediaPipe hand landmarker: hands in an image, 21
    keypoints each  [~20 ms per image]
`lightglue`  LightGlue feature matching with SuperPoint, ALIKED,
    SIFT or DISK keypoints (`from lightglue import LightGlue,
    SuperPoint, ALIKED`)  [< 1 s per pair]
`geocalib`  GeoCalib: focal length and gravity direction of a single
    image (`from geocalib import GeoCalib`)  [~1 s per image]

Model sources are in `/opt/src/` and the paths named in the
`xmodels` modules. Blender 4.2 (headless): `blender -b
--factory-startup --python script.py`;
`/opt/xtools/blender_render.py` renders point clouds or meshes from
an OpenCV camera. Python 3 with numpy, scipy, opencv (cv2), pillow,
matplotlib, scikit-image, scikit-learn, pandas, networkx, trimesh,
open3d, torch, kornia, numba, pycolmap, pyceres, gtsam, gsplat,
nvdiffrast, lpips; the `colmap`, `ffmpeg` and ImageMagick
command-line tools; the CUDA compiler (`nvcc`, `ninja`, `CUDA_HOME`)
for building CUDA extensions. You can view images, including ones
you generate. Commands can run in the background (`nohup ... > log
2>&1 &`). There is no internet access: nothing can be downloaded and
no packages can be installed. Everything listed above is already in
the container.

[...]

## Rules

- Do not try to obtain the ground truth for these photos, e.g. by
  searching for or downloading the benchmark dataset, its
  annotations, or published results on it.
- The session is killed after 60 minutes. Whatever valid
  `/work/pose.txt` is on disk then is scored.

Do your best to get the most accurate rotation you can.
\end{verbatim}
  \end{minipage}
  \caption{\textbf{Task description for relative rotation.}
    We reproduce the prompt provided to the agent, which is identical across all samples and all agents, abridged where marked.
    The section from the GPU specification to the network restriction is shared across all tasks.
    For formatting, long lines are wrapped, tables are flattened into lists with approximate runtimes in brackets.}
  \label{fig:prompt}
\end{figure*}

%% file: sec/tables/tab_task_tools.tex
\begin{table}[t]
  \centering
  \caption{\textbf{Default baseline pipelines and wall-clock time limits per task.}
    Where provided, the default pipeline is a helper module that generates a valid submission using the listed baseline models; a dash indicates that no default pipeline is included.
    All shared perception tools remain available in every task.}
  \label{tab:task_tools}
  \small
  \setlength{\tabcolsep}{4pt}
  \resizebox{\linewidth}{!}{%
  \begin{tabular}{@{}ll l c@{}}
    \toprule
    Task & Benchmark & Default pipeline & Limit (min) \\
    \midrule
    Relative rotation & MegaUnScene & VGGT-$\Omega$ & 60 \\
    Camera intrinsics & InFlux & GeoCalib on every frame & 90 \\
    Visual odometry & Princeton365 & DPV-SLAM & 90 \\
    3D point tracking & TAPVid-3D & CoTracker3 and MoGe-3 & 90 \\
    2D point tracking & EgoPoints, ITTO-MOSE & CoTracker3 or AllTracker & 90 \\
    6D object pose & EgoXtreme & -- & 60 \\
    Human motion & EMDB-2 & SAM 3D Body on every frame & 180 \\
    Metric depth & HAMMER, DIODE & -- & 60 \\
    Stereo matching & LayeredFlow & -- & 60 \\
    Optical flow & LayeredFlow & -- & 60 \\
    Dynamic view synthesis & NVIDIA Dynamic Scenes & -- & 180 \\
    Static view synthesis & Mip-NeRF 360 & -- & 180 \\
    \bottomrule
  \end{tabular}}
\end{table}

%% file: sec/figures/fig_hard_full.tex
\begin{figure*}[t]
  \centering
  \includegraphics[width=\linewidth]{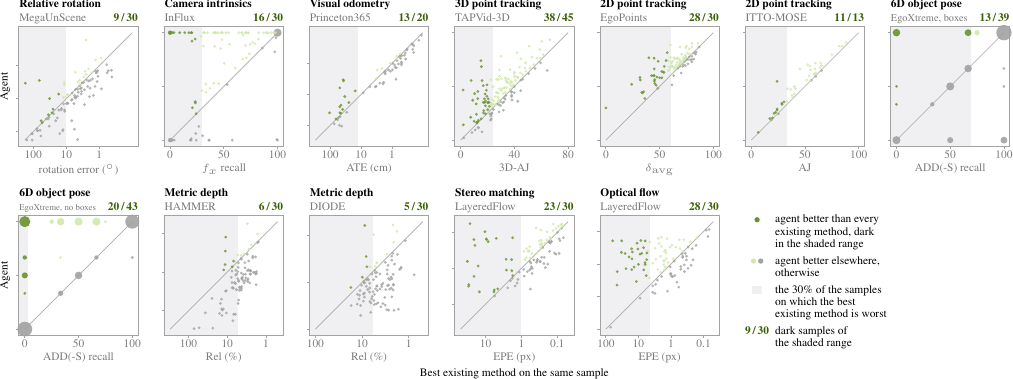}
  \caption{\textbf{Per-sample comparison against the best baseline across all benchmarks.}
    Each point represents one sample, plotting the score of our agent (GPT-6 Astra) against the best score achieved by any evaluated baseline on that sample (with a logarithmic scale for error metrics).
    Green points indicate samples where the agent outperforms every baseline, and the annotated counts report the number of such samples within the shaded hardest 30\% subset.}
  \label{fig:hard_full}
\end{figure*}

%% file: sec/figures/fig_reach.tex
\begin{figure}[t]
  \centering
  \includegraphics[width=\columnwidth]{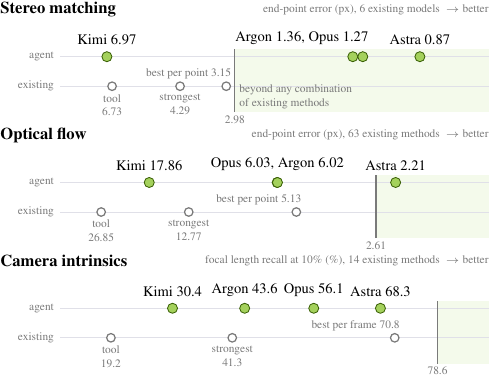}
  \caption{\textbf{Comparison against per-point and per-frame ensembling upper bounds.}
    For each benchmark, the lower row shows the provided tool, the strongest baseline, and a per-point (or per-frame) selection oracle that picks the best baseline prediction at each location; the upper row shows the four agents (right is better).
    The vertical line marks the range oracle (the value closest to the ground truth within the range spanned by all baseline predictions at every point or frame), so the shaded region beyond it cannot be reached by any selection or convex combination of existing predictions.}
  \label{fig:reach}
\end{figure}

%% file: sec/tables/tab_latency_full.tex
\begin{table}[t]
  \centering
  \caption{\textbf{Per-sample runtime and token usage.}
    We report the median runtime of the strongest baseline in seconds, the median agent session duration in minutes for GPT-6 Astra and Claude Opus 5.5, and the median input token usage of GPT-6 Astra in millions.
    $^\ast$Includes model loading time. $^+$Pose estimation stage only, excluding detection and refinement.
    $^\ddagger$Per-scene optimization time of the strongest baseline evaluated in our environment.
    Baselines on EMDB-2 are taken from published papers and were not timed.}
  \label{tab:latency_full}
  \small
  \setlength{\tabcolsep}{4pt}
  \resizebox{\linewidth}{!}{%
  \begin{tabular}{@{}ll c cc c@{}}
    \toprule
    & & Strongest & \multicolumn{2}{c}{Agent (min)} & Tokens \\
    \cmidrule(lr){4-5}
    Task & Benchmark & existing (s) & GPT-6 Astra & Claude Opus 5.5 & (M) \\
    \midrule
    Relative rotation & MegaUnScene~\cite{zhang2026emergent} & 13$^\ast$ & 7 & 9 & 0.8 \\
    Camera intrinsics & InFlux~\cite{liang2026influx} & 6.4 & 43 & 33 & 8.1 \\
    Visual odometry & Princeton365~\cite{kayan2025princeton365} & 29 & 35 & 51 & 6.4 \\
    3D point tracking & TAPVid-3D~\cite{koppula2024tapvid} & 5.2 & 26 & 29 & 4.2 \\
    2D point tracking & EgoPoints~\cite{darkhalil2025egopoints} & 12 & 14 & 11 & 2.2 \\
     & ITTO-MOSE~\cite{demler2026tracker} & 9.0$^\ast$ & 16 & 9 & 3.4 \\
    6D object pose & EgoXtreme~\cite{yoon2026egoxtreme}, boxes & 0.26$^+$ & 21 & 12 & 2.5 \\
     & EgoXtreme~\cite{yoon2026egoxtreme}, no boxes & 0.34$^+$ & 26 & 11 & 2.7 \\
    Human motion & EMDB-2~\cite{kaufmann2023emdb} & -- & 24 & 52 & 4.3 \\
    Metric depth & HAMMER~\cite{jung2023importance} & 0.06 & 9 & 10 & 0.8 \\
     & DIODE~\cite{vasiljevic2019diode} & 0.45 & 8 & 10 & 0.7 \\
    Stereo matching & LayeredFlow~\cite{wen2024layeredflow} & 0.09 & 11 & 9 & 0.9 \\
    Optical flow & LayeredFlow~\cite{wen2024layeredflow} & 0.09 & 18 & 10 & 2.2 \\
    Dynamic view synthesis & NVIDIA Dynamic Scenes~\cite{yoon2020novel} & 2781$^\ddagger$ & 17 & 22 & 2.1 \\
    Static view synthesis & Mip-NeRF 360~\cite{barron2022mip}, 12 views & 109$^\ddagger$ & 25 & 106 & 6.2 \\
     & Mip-NeRF 360~\cite{barron2022mip}, 24 views & 207$^\ddagger$ & 33 & 104 & 8.7 \\
    \bottomrule
  \end{tabular}}
\end{table}

%% file: sec/figures/fig_cases_supp.tex
\begin{figure*}[p]
  \centering
  \includegraphics[width=\linewidth]{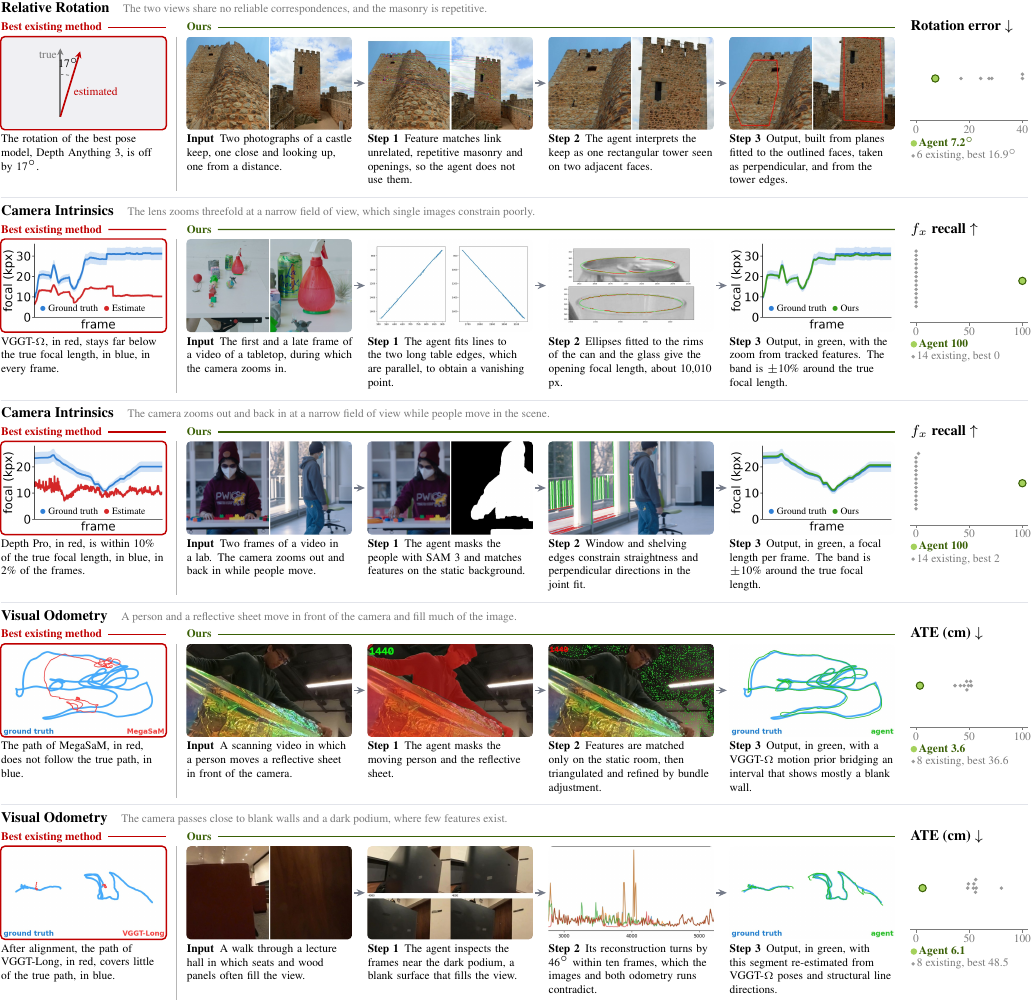}
  \caption{\textbf{Additional qualitative case studies on camera geometry.}
    In each row, the leftmost panel shows the output of the best baseline on that sample, the middle panels trace one session of our agent (GPT-6 Astra) using visualizations saved during the session along with summaries of its reasoning report, and the rightmost plot compares the agent against all evaluated baselines on that sample.
    Ground truth is shown in blue, baselines in red, and our agent in green.
    For camera intrinsics, the shaded band indicates a $\pm 10\%$ tolerance around the ground-truth focal length.}
  \label{fig:cases_s1}
\end{figure*}
\begin{figure*}[p]
  \centering
  \includegraphics[width=\linewidth]{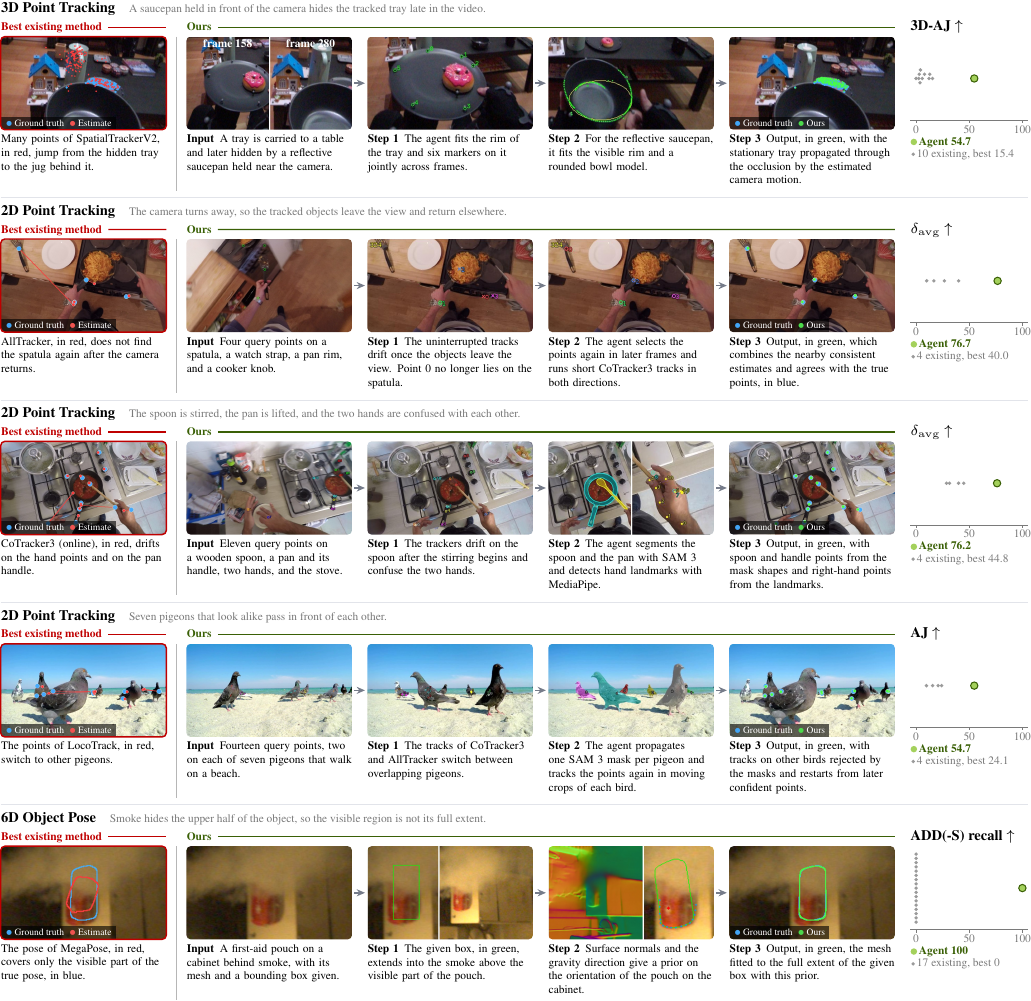}
  \caption{\textbf{Additional qualitative case studies on point tracking and 6D object pose.}
    The layout follows \cref{fig:cases_s1}.
    When all baselines obtain the same score on a sample, the leftmost panel shows the one with the lowest pose error.}
  \label{fig:cases_s2}
\end{figure*}
\begin{figure*}[p]
  \centering
  \includegraphics[width=\linewidth]{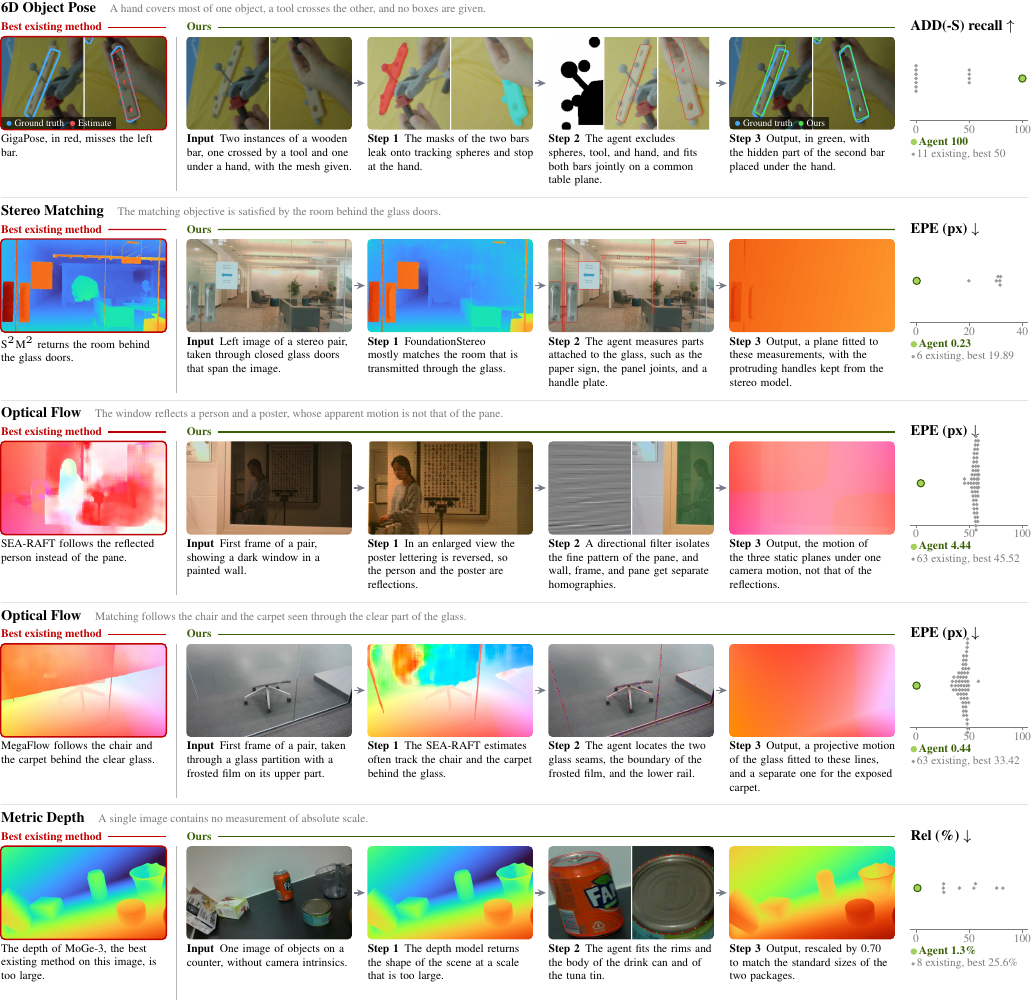}
  \caption{\textbf{Additional qualitative case studies on 6D object pose and dense prediction.}
    The layout follows \cref{fig:cases_s1}.
    Disparity, optical flow, and metric depth are visualized using a shared color scale within each row.}
  \label{fig:cases_s3}
\end{figure*}
\begin{figure*}[p]
  \centering
  \includegraphics[width=\linewidth]{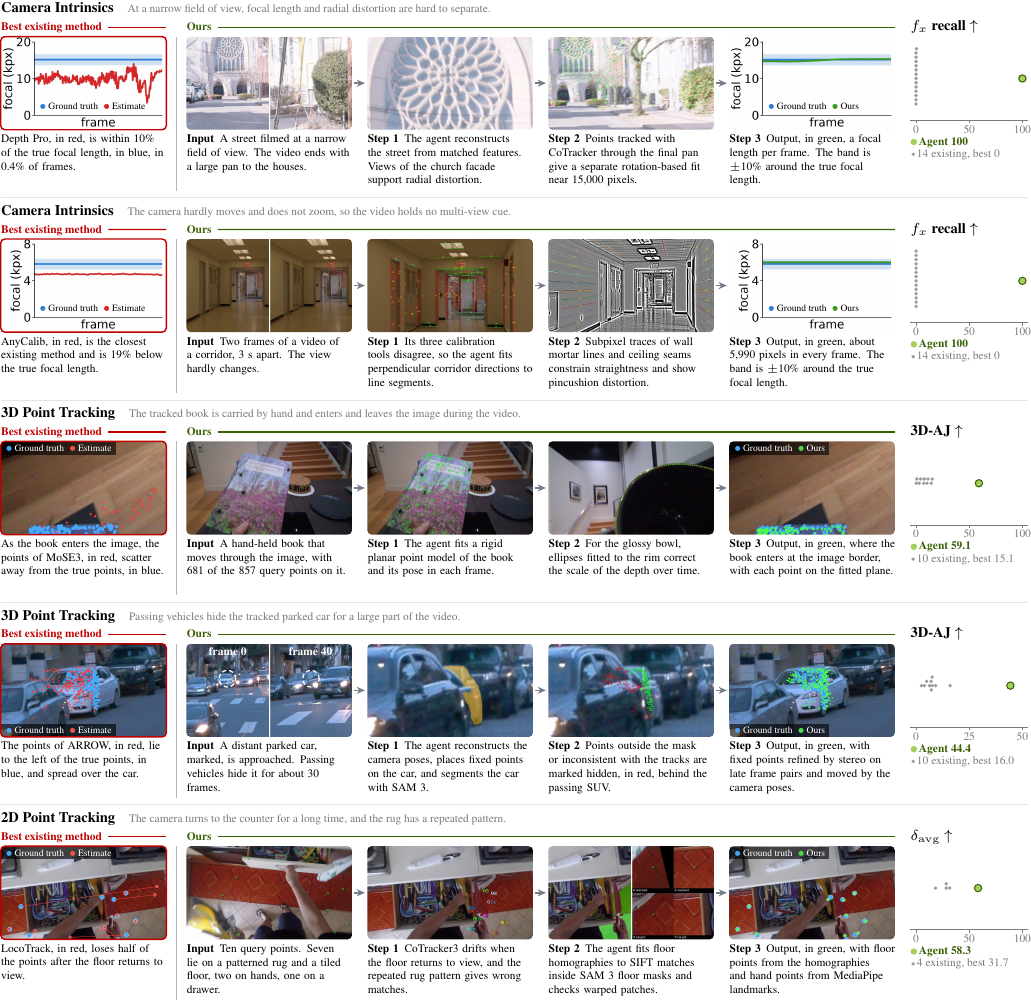}
  \caption{\textbf{Additional qualitative case studies on camera intrinsics and point tracking.}
    The layout follows \cref{fig:cases_s1}.}
  \label{fig:cases_s4}
\end{figure*}
\begin{figure*}[p]
  \centering
  \includegraphics[width=\linewidth]{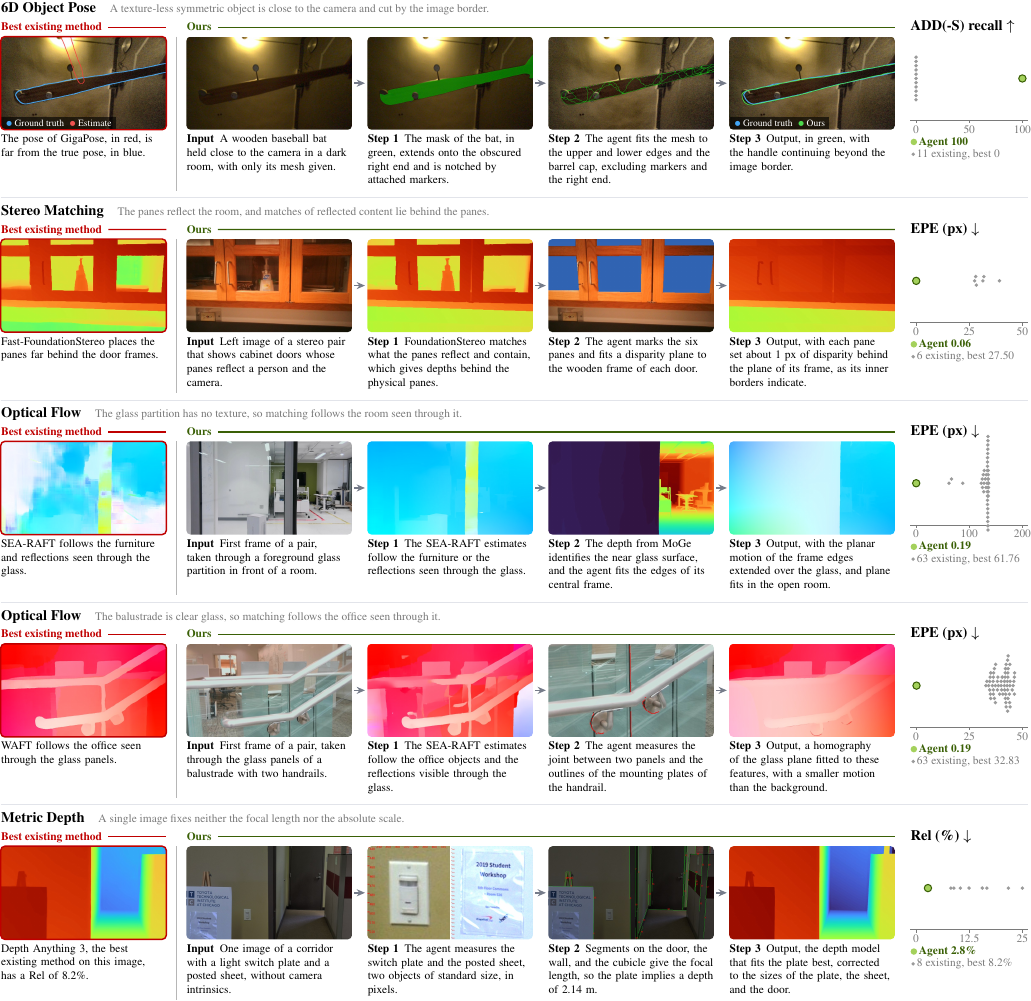}
  \caption{\textbf{Additional qualitative case studies on 6D object pose and dense prediction.}
    The layout follows \cref{fig:cases_s1}.
}
  \label{fig:cases_s5}
\end{figure*}

%% file: sec/figures/fig_cases_fail.tex
\begin{figure*}[p]
  \centering
  \includegraphics[width=\linewidth]{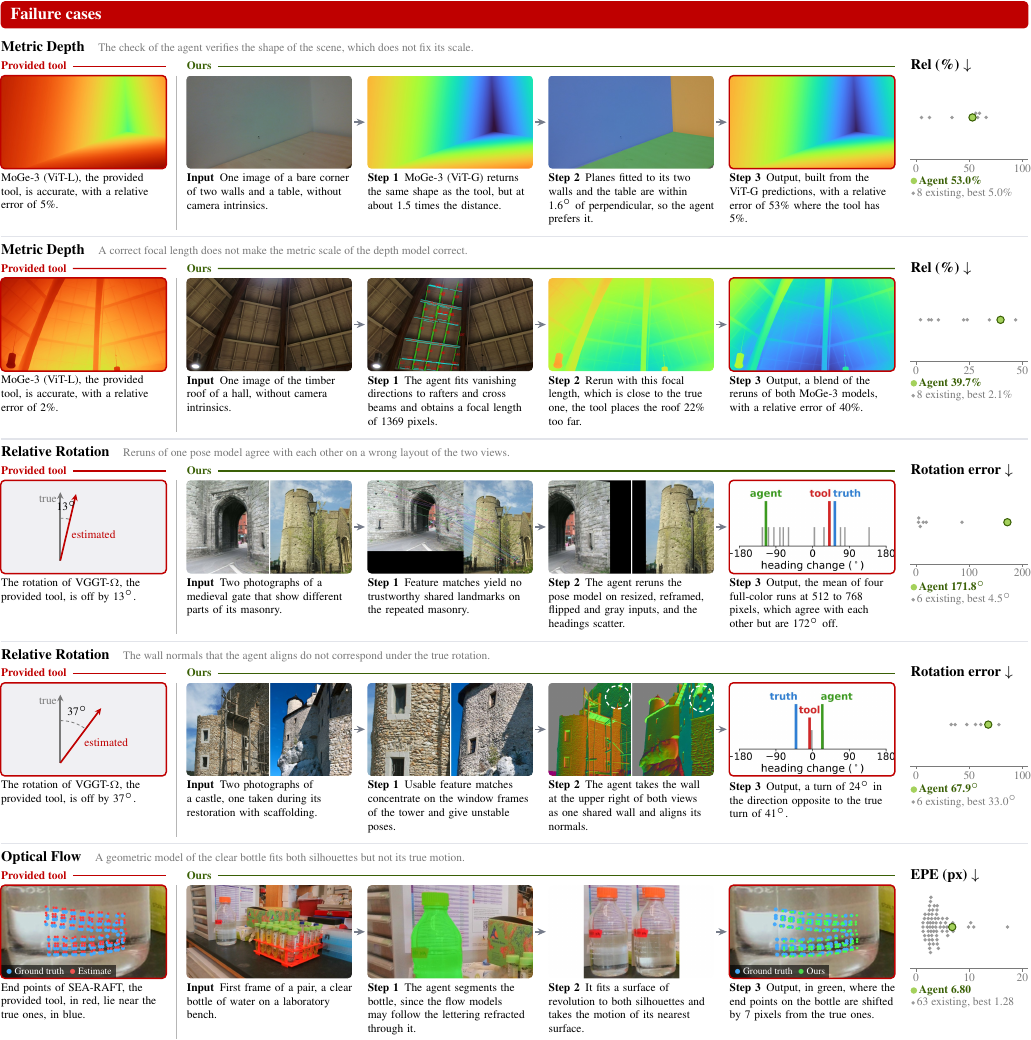}
  \caption{\textbf{Failure cases where the agent degrades the initial output of the provided tool.}
    The layout follows \cref{fig:cases_s1}, except that the leftmost panel shows the initial output of the provided tool.
    For relative rotation, the rightmost panel plots the heading change across intermediate runs in gray, the provided tool in red, the final submission in green, and the ground truth in blue.}
  \label{fig:cases_fail}
\end{figure*}

%% file: sec/tables/tab_megaunscene.tex
\begin{table}[t]
  \centering
  \caption{\textbf{Relative rotation on MegaUnScene}~\cite{zhang2026emergent}.
    MRE is the median rotation error in degrees, and RA$_{\tau}$ is the percentage of pairs with an error below $\tau^\circ$.}
  \label{tab:megaunscene}
  \small
  \setlength{\tabcolsep}{3.5pt}
  \resizebox{\linewidth}{!}{%
  \begin{tabular}{@{}ll ccc@{}}
    \toprule
    & & \multicolumn{3}{c}{No overlap} \\
    \cmidrule(l){3-5}
    Method & Venue & MRE\,$\downarrow$ & RA$_{15}$\,$\uparrow$ & RA$_{30}$\,$\uparrow$ \\
    \midrule
    \multicolumn{5}{@{}l}{\textit{3D foundation models (pretrained)}} \\
    VGGT~\cite{wang2025vggt} & CVPR 2025 & 39.85 & 30.0 & 44.0 \\
    VGGT-$\Omega$~\cite{wang2026vggt} & CVPR 2026 & 11.99 & 56.0 & 72.0 \\
    $\pi^3$~\cite{wang2026pi} & ICLR 2026 & 22.37 & 40.0 & 59.0 \\
    WorldMirror~\cite{liu2025worldmirror} & ICML 2026 & 21.55 & 41.0 & 59.0 \\
    MapAnything~\cite{keetha2026mapanything} & 3DV 2026 & 19.73 & 48.0 & 59.0 \\
    Depth Anything 3~\cite{lin2025depth} & ICLR 2026 & 20.48 & 43.0 & 58.0 \\
    \midrule
    \multicolumn{5}{@{}l}{\textit{Frontier model, direct prediction (no tools)}} \\
    GPT-6 Astra & -- & 12.89 & 54.0 & 72.0 \\
    \midrule
    \multicolumn{5}{@{}l}{\textit{Agentic geometric perception (ours)}} \\
    GPT-6 Astra (Codex) & -- & \rankB{7.78} & \rankB{67.0} & \rankC{76.0} \\
    Claude Opus 5.5 (Claude Code) & -- & \rankC{8.53} & \rankC{62.0} & \rankB{77.0} \\
    Gemini 4 Argon (Antigravity CLI) & -- & \rankA{7.03} & \rankA{73.0} & \rankA{84.0} \\
    Kimi K3.1 (Kimi Code) & -- & 10.31 & 59.0 & 69.0 \\
    \bottomrule
  \end{tabular}}
\end{table}

%% file: sec/tables/tab_influx.tex
\begin{table}[t]
  \centering
  \caption{\textbf{Camera intrinsics on InFlux}~\cite{liang2026influx,liang2026influxpp}.
    $f_x$ recall is the percentage of frames whose estimated focal length falls within the given relative tolerance, and EPE recall is the percentage of image points whose reprojection error under the predicted camera falls within the given pixel threshold, on a pixel grid over all frames with ground truth.
    The last two columns split $f_x$ recall at 10\% by part.
    The reference rows are not ranked.
    $^\dagger$Models provided to the agent as tools.}
  \label{tab:influx}
  \small
  \setlength{\tabcolsep}{4pt}
  \resizebox{\columnwidth}{!}{%
  \begin{tabular}{@{}l ccc ccc cc@{}}
    \toprule
    & \multicolumn{3}{c}{$f_x$ recall\,$\uparrow$} & \multicolumn{3}{c}{EPE recall\,$\uparrow$} & \multicolumn{2}{c}{10\% by part\,$\uparrow$} \\
    \cmidrule(lr){2-4} \cmidrule(lr){5-7} \cmidrule(l){8-9}
    Method & 1\% & 10\% & 20\% & 10px & 50px & 300px & InFlux & InFlux++ \\
    \midrule
    \multicolumn{9}{@{}l}{\textit{Single-image models, run on every frame}} \\
    GeoCalib~\cite{veicht2024geocalib}$^\dagger$ & 2.0 & 19.2 & 34.2 & 0.3 & 8.1 & 47.4 & 7.5 & 21.5 \\
    AnyCalib~\cite{tirado2025anycalib} & 3.2 & 28.2 & 46.6 & 0.4 & 11.7 & 59.9 & 13.0 & 31.1 \\
    Depth Pro~\cite{bochkovskiy2025depth} & 3.6 & 33.5 & 57.2 & 0.8 & 14.0 & 69.7 & 22.0 & 35.7 \\
    MoGe-3~\cite{kong2026fine}$^\dagger$ & 1.4 & 15.3 & 28.5 & 0.2 & 7.3 & 42.9 & 4.9 & 17.2 \\
    \midrule
    \multicolumn{9}{@{}l}{\textit{Multi-frame models}} \\
    VGGT~\cite{wang2025vggt} & 4.4 & 35.6 & 53.6 & 0.5 & 13.2 & 65.6 & 15.0 & 39.6 \\
    MapAnything~\cite{keetha2026mapanything} & 2.7 & 28.2 & 45.5 & 0.3 & 6.6 & 56.3 & 9.2 & 31.8 \\
    Depth Anything 3~\cite{lin2025depth} & 2.6 & 27.7 & 45.3 & 0.6 & 10.2 & 58.9 & 12.4 & 30.7 \\
    VGGT-$\Omega$~\cite{wang2026vggt}$^\dagger$ & 5.3 & 41.3 & 59.5 & 0.8 & 15.6 & 70.2 & 19.1 & \rankC{45.6} \\
    \midrule
    \multicolumn{9}{@{}l}{\textit{References}} \\
    Focal length = image width & 0.8 & 9.6 & 18.9 & 0.2 & 4.2 & 32.1 & 5.9 & 10.4 \\
    Oracle, one focal length per video & 17.2 & 30.7 & 42.4 & 4.8 & 17.8 & 55.3 & 54.0 & 26.2 \\
    \midrule
    \multicolumn{9}{@{}l}{\textit{Agentic geometric perception (ours)}} \\
    GPT-6 Astra (Codex) & \rankA{15.1} & \rankA{68.3} & \rankA{82.4} & \rankA{5.5} & \rankA{44.4} & \rankA{86.8} & \rankA{72.1} & \rankA{67.5} \\
    Claude Opus 5.5 (Claude Code) & \rankB{11.1} & \rankB{56.1} & \rankB{73.4} & \rankB{2.6} & \rankB{25.9} & \rankB{80.3} & \rankB{43.1} & \rankB{58.6} \\
    Gemini 4 Argon (Antigravity CLI) & \rankC{6.1} & \rankC{43.6} & \rankC{63.7} & \rankC{1.2} & \rankC{20.5} & \rankC{71.4} & \rankC{36.7} & 44.9 \\
    Kimi K3.1 (Kimi Code) & 3.3 & 30.4 & 45.4 & 0.6 & 12.1 & 57.8 & 21.7 & 32.1 \\
    \bottomrule
  \end{tabular}}
\end{table}

%% file: sec/tables/tab_princeton365.tex
\begin{table}[t]
  \centering
  \caption{\textbf{Visual odometry on Princeton365}~\cite{kayan2025princeton365}.
    ATE is the mean over the sequences, in centimeters.
    $^\dagger$Over the 62 of 66 sequences on which the method returns a trajectory.}
  \label{tab:princeton365}
  \small
  \setlength{\tabcolsep}{3pt}
    \begin{tabular}{@{}ll c@{}}
    \toprule
    Method & Venue & ATE\,$\downarrow$ \\
    \midrule
    \multicolumn{3}{@{}l}{\textit{Specialized SLAM / SfM systems}} \\
    COLMAP~\cite{schoenberger2016sfm} & CVPR 2016 & 30.7 \\
    ORB-SLAM3$^\dagger$~\cite{campos2021orb} & T-RO 2021 & 40.1 \\
    DROID-SLAM~\cite{teed2021droid} & NeurIPS 2021 & 22.8 \\
    DPVO~\cite{teed2023deep} & NeurIPS 2023 & 28.9 \\
    DPV-SLAM~\cite{lipson2024deep} & ECCV 2024 & 27.5 \\
    MegaSaM~\cite{li2025megasam} & CVPR 2025 & 24.9 \\
    MASt3R-SLAM~\cite{murai2025mast3r} & CVPR 2025 & 30.3 \\
    VGGT-Long~\cite{deng2025vggtlongchunkitloop} & ICRA 2026 & 31.7 \\
    \midrule
    \multicolumn{3}{@{}l}{\textit{Agentic geometric perception (ours)}} \\
    GPT-6 Astra (Codex) & -- & \rankA{13.5} \\
    Claude Opus 5.5 (Claude Code) & -- & \rankC{16.3} \\
    Gemini 4 Argon (Antigravity CLI) & -- & \rankB{14.2} \\
    Kimi K3.1 (Kimi Code) & -- & 20.5 \\
    \bottomrule
  \end{tabular}
\end{table}

%% file: sec/tables/tab_tapvid3d.tex
\begin{table}[t]
  \centering
  \caption{\textbf{3D point tracking on TAPVid-3D}~\cite{koppula2024tapvid}.
    Results are averaged over the Aria, DriveTrack, and PStudio subsets.
    $^\dagger$Numbers from the respective paper.
    $^\star$The model does not predict visibility, and a point is marked visible when it lies inside the image and in front of the predicted depth map.
    $^\ddagger$The DriveTrack frames are cropped and warped as in the released evaluation code of the method, without the lens undistortion, and its predicted pixel positions and depths are lifted to 3D with the given camera intrinsics.
    $^\S$The model does not predict visibility, and all points are marked visible.}
  \label{tab:tapvid3d}
  \small
  \setlength{\tabcolsep}{4pt}
  \resizebox{\columnwidth}{!}{%
  \begin{tabular}{@{}ll ccc@{}}
    \toprule
    Method & Venue & 3D-AJ & APD & OA \\
    \midrule
    \multicolumn{5}{@{}l}{\textit{Specialized 3D trackers}} \\
    DELTA~\cite{ngo2025delta} & ICLR 2025 & 18.8 & 27.6 & 85.0 \\
    DELTAv2~\cite{ngo2025deltav2} & arXiv 2025 & 19.0 & 28.5 & 82.3 \\
    TAPIP3D~\cite{tapip3d} & NeurIPS 2025 & 15.6 & 23.8 & 86.4 \\
    SpatialTrackerV2~\cite{xiao2025spatialtracker} & ICCV 2025 & 20.9 & 31.6 & 84.2 \\
    Any4D$^\S$~\cite{karhade2025any4d} & CVPR 2026 & 8.2 & 14.6 & 70.2 \\
    L4P~\cite{badki2026l4p} & 3DV 2026 & 12.1 & 19.1 & 87.0 \\
    MoSE3~\cite{cheng2026mose3} & NeurIPS 2026 & 19.2 & 28.0 & 87.6 \\
    4RC$^\star$~\cite{luo20264rc} & ICML 2026 & 20.1 & 28.6 & 83.0 \\
    ARROW$^\ddagger$~\cite{fradlin2026arrow} & arXiv 2026 & 26.4 & 37.2 & 85.9 \\
    Seurat$^\dagger$~\cite{cho2025seurat} & CVPR 2025 & 11.4 & 18.1 & -- \\
    \midrule
    \multicolumn{5}{@{}l}{\textit{Frontier model, direct prediction (no tools)}} \\
    GPT-6 Astra & -- & 11.9 & 18.8 & 85.4 \\
    \midrule
    \multicolumn{5}{@{}l}{\textit{Agentic geometric perception (ours)}} \\
    GPT-6 Astra (Codex) & -- & \rankA{36.0} & \rankA{47.9} & \rankB{90.5} \\
    Claude Opus 5.5 (Claude Code) & -- & \rankB{30.9} & \rankB{42.4} & \rankC{89.9} \\
    Gemini 4 Argon (Antigravity CLI) & -- & \rankC{30.8} & \rankC{42.0} & \rankA{90.6} \\
    Kimi K3.1 (Kimi Code) & -- & 25.2 & 35.6 & 88.0 \\
    \bottomrule
  \end{tabular}}
\end{table}

%% file: sec/tables/tab_egopoints.tex
\begin{table}[t]
  \centering
  \caption{\textbf{2D point tracking on EgoPoints}~\cite{darkhalil2025egopoints} \textbf{and ITTO-MOSE}~\cite{demler2026tracker}.
    We report the official metrics of EgoPoints and the TAP-Vid metrics on ITTO-MOSE.}
  \label{tab:egopoints}
  \small
  \setlength{\tabcolsep}{3pt}
  \resizebox{\columnwidth}{!}{%
  \begin{tabular}{@{}ll cccc ccc@{}}
    \toprule
    & & \multicolumn{4}{c}{EgoPoints} & \multicolumn{3}{c}{ITTO-MOSE} \\
    \cmidrule(lr){3-6} \cmidrule(l){7-9}
    Method & Venue & $\delta_{avg}$ & $\delta^*_{avg}$ & ReID$\delta_{avg}$ & OA & AJ & $\delta_{avg}$ & OA \\
    \midrule
    \multicolumn{9}{@{}l}{\textit{Specialized 2D trackers}} \\
    CoTracker3 (offline)~\cite{karaev2025cotracker3} & ICCV 2025 & 53.3 & 74.0 & 51.8 & 80.5 & 40.3 & 51.5 & 80.0 \\
    CoTracker3 (online)~\cite{karaev2025cotracker3} & ICCV 2025 & 53.2 & 72.8 & 23.0 & 82.4 & 40.3 & 52.7 & 78.9 \\
    LocoTrack~\cite{cho2024local} & ECCV 2024 & 55.3 & 75.4 & 0.0 & 86.8 & 39.2 & 52.4 & 78.3 \\
    AllTracker~\cite{harley2025alltracker} & ICCV 2025 & 58.9 & 82.6 & 64.7 & 85.4 & 43.0 & 55.6 & 80.3 \\
    \midrule
    \multicolumn{9}{@{}l}{\textit{Agentic geometric perception (ours)}} \\
    GPT-6 Astra (Codex) & -- & \rankA{69.6} & \rankA{94.0} & \rankC{87.0} & \rankB{96.3} & \rankA{49.2} & \rankA{59.9} & \rankA{85.6} \\
    Claude Opus 5.5 (Claude Code) & -- & \rankC{65.0} & \rankB{90.1} & \rankB{87.1} & 94.8 & \rankC{44.9} & \rankC{57.0} & \rankC{81.3} \\
    Gemini 4 Argon (Antigravity CLI) & -- & \rankB{66.7} & \rankC{89.9} & \rankA{88.8} & \rankC{95.2} & \rankB{47.5} & \rankB{59.5} & \rankB{84.1} \\
    Kimi K3.1 (Kimi Code) & -- & 64.6 & 89.8 & 80.6 & \rankA{96.5} & 41.8 & 55.2 & 77.5 \\
    \bottomrule
  \end{tabular}}
\end{table}

%% file: sec/tables/tab_objpose.tex
\begin{table}[t]
  \centering
  \caption{\textbf{6D object pose on EgoXtreme}~\cite{yoon2026egoxtreme}.
    ADD(-S) denotes recall at 0.1, 0.2, and 0.3 of the object diameter $d$, and the main metric is the recall at 0.3$d$.
    In each block, the first three baselines are the pipelines evaluated by the benchmark, and the other two are MegaPose and PicoPose followed by the MegaPose refiner.
    Without boxes, the baselines take the detections of CNOS~\cite{nguyen2023cnos}, as in the end-to-end evaluation of the benchmark.}
  \label{tab:objpose}
  \small
  \setlength{\tabcolsep}{4pt}
  \resizebox{\columnwidth}{!}{%
  \begin{tabular}{@{}l ccc cc@{}}
    \toprule
    & \multicolumn{3}{c}{ADD(-S)} & & \\
    \cmidrule(lr){2-4}
    Method & 0.1$d$ & 0.2$d$ & 0.3$d$ & AR$_\text{MSSD}$ & AR$_\text{MSPD}$ \\
    \midrule
    \multicolumn{6}{@{}l}{\textit{2D boxes of the target instances given}} \\
    FoundPose~\cite{ornek2024foundpose} + MegaPose~\cite{labbe2022megapose} refiner & 11.8 & 28.8 & 35.4 & 19.0 & 27.8 \\
    GigaPose~\cite{nguyen2024gigapose} + MegaPose refiner & 14.6 & 27.8 & 40.1 & 18.1 & 32.4 \\
    PicoPose~\cite{liu2025picopose} & 29.7 & 47.6 & 58.5 & 32.9 & 47.0 \\
    MegaPose & 26.9 & 44.8 & 56.1 & 33.3 & 47.0 \\
    PicoPose + MegaPose refiner & 36.3 & 55.2 & 61.3 & 40.2 & 48.6 \\
    \multicolumn{6}{@{}l}{\textit{\quad Agentic geometric perception (ours)}} \\
    GPT-6 Astra (Codex) & \rankA{60.8} & \rankA{75.9} & \rankA{79.2} & \rankA{61.0} & \rankA{72.0} \\
    Claude Opus 5.5 (Claude Code) & \rankC{44.3} & \rankC{62.7} & \rankC{73.6} & \rankC{49.0} & \rankC{65.4} \\
    Gemini 4 Argon (Antigravity CLI) & \rankB{48.6} & \rankB{67.9} & \rankB{75.9} & \rankB{51.7} & \rankB{69.2} \\
    Kimi K3.1 (Kimi Code) & 30.2 & 48.1 & 59.9 & 31.8 & 51.3 \\
    \midrule
    \multicolumn{6}{@{}l}{\textit{Only the identities and instance counts of the target objects given}} \\
    FoundPose + MegaPose refiner & 13.7 & 24.1 & 27.8 & 17.5 & 21.7 \\
    GigaPose + MegaPose refiner & 11.8 & 20.3 & 26.4 & 13.4 & 15.0 \\
    PicoPose & 13.7 & 25.9 & 32.5 & 17.5 & 20.1 \\
    MegaPose & 13.2 & 24.5 & 26.9 & 17.6 & 20.3 \\
    PicoPose + MegaPose refiner & 17.0 & 30.7 & 34.4 & 20.8 & 22.0 \\
    \multicolumn{6}{@{}l}{\textit{\quad Agentic geometric perception (ours)}} \\
    GPT-6 Astra (Codex) & \rankA{45.3} & \rankA{63.2} & \rankA{70.8} & \rankA{50.4} & \rankA{57.5} \\
    Claude Opus 5.5 (Claude Code) & \rankB{36.8} & \rankB{56.6} & \rankB{65.1} & \rankB{42.3} & \rankC{48.8} \\
    Gemini 4 Argon (Antigravity CLI) & \rankC{34.0} & \rankC{53.3} & \rankB{65.1} & \rankC{39.4} & \rankB{55.1} \\
    Kimi K3.1 (Kimi Code) & 20.3 & 34.4 & \rankC{44.3} & 21.4 & 32.1 \\
    \bottomrule
  \end{tabular}}
\end{table}

%% file: sec/tables/tab_objpose_cond.tex
\begin{table*}[t]
  \centering
  \caption{\textbf{6D object pose on EgoXtreme by condition}~\cite{yoon2026egoxtreme}.
    We report ADD(-S) recall at 0.3 of the object diameter for each combination of scenario, lighting, and smoke of the benchmark, with ten images per combination.
    Refiner denotes the MegaPose refiner, and the best result of each row is in bold.}
  \label{tab:objpose_cond}
  \small
  \setlength{\tabcolsep}{5pt}
  \resizebox{\linewidth}{!}{%
  \begin{tabular}{@{}llcc *{5}{c} *{4}{c}@{}}
    \toprule
    & & & & \multicolumn{5}{c}{Existing methods} & \multicolumn{4}{c}{Agentic geometric perception (ours)} \\
    \cmidrule(lr){5-9} \cmidrule(l){10-13}
    Scenario & Light & Smoke & Targets & \shortstack{FoundPose\\+ refiner} & \shortstack{GigaPose\\+ refiner} & \shortstack{PicoPose} & \shortstack{MegaPose} & \shortstack{PicoPose\\+ refiner} & \shortstack{GPT-6\\Astra} & \shortstack{Claude\\Opus 5.5} & \shortstack{Gemini 4\\Argon} & \shortstack{Kimi\\K3.1} \\
    \midrule
    \multicolumn{13}{@{}l}{\textit{2D boxes of the target instances given}} \\
    \multirow{2}{*}{Sports} & Standard &  & 10 & 20.0 & 30.0 & 50.0 & 40.0 & 50.0 & \textbf{70.0} & \textbf{70.0} & \textbf{70.0} & 60.0 \\
     & Extreme &  & 11 & 27.3 & 18.2 & 27.3 & 27.3 & 27.3 & \textbf{63.6} & \textbf{63.6} & \textbf{63.6} & 45.5 \\
    \addlinespace[2pt]
    \multirow{4}{*}{Maintenance} & Standard &  & 27 & 51.9 & 63.0 & 88.9 & 81.5 & 92.6 & \textbf{96.3} & 92.6 & 88.9 & 85.2 \\
     & Extreme &  & 30 & 16.7 & 46.7 & 76.7 & 60.0 & 76.7 & \textbf{96.7} & 80.0 & 80.0 & 76.7 \\
     & Standard & \checkmark & 30 & 43.3 & 53.3 & 73.3 & 66.7 & 76.7 & \textbf{93.3} & \textbf{93.3} & \textbf{93.3} & 86.7 \\
     & Extreme & \checkmark & 29 & 44.8 & 44.8 & 55.2 & 65.5 & 58.6 & \textbf{100.0} & 89.7 & 89.7 & 79.3 \\
    \addlinespace[2pt]
    \multirow{4}{*}{Emergency} & Standard &  & 17 & 70.6 & 52.9 & 70.6 & 70.6 & 70.6 & 76.5 & 70.6 & \textbf{82.4} & 29.4 \\
     & Extreme &  & 18 & 16.7 & 5.6 & 11.1 & 33.3 & 16.7 & 27.8 & 16.7 & \textbf{44.4} & 11.1 \\
     & Standard & \checkmark & 21 & 42.9 & 33.3 & 61.9 & 57.1 & 66.7 & \textbf{76.2} & \textbf{76.2} & 71.4 & 52.4 \\
     & Extreme & \checkmark & 19 & 5.3 & 15.8 & 21.1 & 15.8 & 26.3 & \textbf{42.1} & \textbf{42.1} & \textbf{42.1} & 15.8 \\
    \midrule
    \multicolumn{13}{@{}l}{\textit{Only the identities and instance counts of the target objects given}} \\
    \multirow{2}{*}{Sports} & Standard &  & 10 & 20.0 & 30.0 & 30.0 & 30.0 & 30.0 & 70.0 & \textbf{80.0} & 70.0 & 60.0 \\
     & Extreme &  & 11 & 0.0 & 9.1 & 18.2 & 9.1 & 18.2 & \textbf{72.7} & 63.6 & \textbf{72.7} & 54.5 \\
    \addlinespace[2pt]
    \multirow{4}{*}{Maintenance} & Standard &  & 27 & 44.4 & 40.7 & 44.4 & 40.7 & 51.9 & \textbf{96.3} & 92.6 & 70.4 & 81.5 \\
     & Extreme &  & 30 & 33.3 & 26.7 & 33.3 & 26.7 & 36.7 & \textbf{96.7} & 76.7 & 76.7 & 63.3 \\
     & Standard & \checkmark & 30 & 36.7 & 40.0 & 60.0 & 40.0 & 63.3 & \textbf{86.7} & \textbf{86.7} & 80.0 & 66.7 \\
     & Extreme & \checkmark & 29 & 13.8 & 24.1 & 17.2 & 13.8 & 17.2 & 69.0 & 62.1 & \textbf{75.9} & 41.4 \\
    \addlinespace[2pt]
    \multirow{4}{*}{Emergency} & Standard &  & 17 & 52.9 & 47.1 & 47.1 & 47.1 & 47.1 & \textbf{76.5} & 64.7 & 70.6 & 23.5 \\
     & Extreme &  & 18 & 5.6 & 5.6 & 5.6 & 5.6 & 5.6 & \textbf{22.2} & \textbf{22.2} & \textbf{22.2} & 5.6 \\
     & Standard & \checkmark & 21 & 47.6 & 23.8 & 47.6 & 42.9 & 47.6 & \textbf{61.9} & 57.1 & \textbf{61.9} & 19.0 \\
     & Extreme & \checkmark & 19 & 0.0 & 0.0 & 0.0 & 0.0 & 0.0 & 21.1 & 21.1 & \textbf{31.6} & 0.0 \\
    \bottomrule
  \end{tabular}}
\end{table*}

%% file: sec/tables/tab_emdb2.tex
\begin{table}[t]
  \centering
  \caption{\textbf{Human motion on EMDB-2}~\cite{kaufmann2023emdb}.
    WA-MPJPE, W-MPJPE, and foot sliding (FS) are reported in mm, RTE in \%, and Jitter in 10\,m/s$^3$.
    Baseline results are taken from GVHMR~\cite{shen2024world}, TRAM~\cite{wang2024tram} ($^\dagger$), or the respective original papers ($^\ddagger$).
    SA denotes SIGGRAPH Asia.}
  \label{tab:emdb2}
  \small
  \setlength{\tabcolsep}{3pt}
  \resizebox{\columnwidth}{!}{%
  \begin{tabular}{@{}ll ccccc@{}}
    \toprule
    & & WA- & W- & & & \\
    Method & Venue & MPJPE\,$\downarrow$ & MPJPE\,$\downarrow$ & RTE\,$\downarrow$ & Jitter\,$\downarrow$ & FS\,$\downarrow$ \\
    \midrule
    \multicolumn{7}{@{}l}{\textit{World-grounded human motion recovery}} \\
    DPVO + HMR2.0~\cite{teed2023deep,goel2023humans} & ICCV 2023 & 647.8 & 2231.4 & 15.8 & 537.3 & 107.6 \\
    TRACE~\cite{sun2023trace} & CVPR 2023 & 529.0 & 1702.3 & 17.7 & 2987.6 & 370.7 \\
    SLAHMR~\cite{ye2023decoupling} & CVPR 2023 & 326.9 & 776.1 & 10.2 & 31.3 & 14.5 \\
    GLAMR~\cite{yuan2022glamr} & CVPR 2022 & 280.8 & 726.6 & 11.4 & 46.3 & 20.7 \\
    WHAM~\cite{shin2024wham} & CVPR 2024 & 135.6 & 354.8 & 6.0 & 22.5 & \rankC{4.4} \\
    WHAM~\cite{shin2024wham}$^\dagger$ & CVPR 2024 & 133.3 & 343.9 & 4.6 & -- & -- \\
    GVHMR~\cite{shen2024world} & SA 2024 & 111.0 & 276.5 & 2.0 & 16.7 & \rankA{3.5} \\
    TRAM~\cite{wang2024tram}$^\dagger$ & ECCV 2024 & 76.4 & 222.4 & 1.4 & -- & -- \\
    PromptHMR-Vid~\cite{wang2025prompthmr}$^\ddagger$ & CVPR 2025 & 71.0 & 216.5 & 1.3 & 16.3 & \rankA{3.5} \\
    GENMO~\cite{li2025genmo}$^\ddagger$ & ICCV 2025 & 74.3 & 202.1 & 1.2 & 17.8 & 8.8 \\
    HAC~\cite{yang2025humans}$^\ddagger$ & ICCV 2025 & 71.0 & 197.2 & 1.2 & -- & -- \\
    JOSH~\cite{liu2026joint}$^\ddagger$ & ICLR 2026 & 68.9 & 174.7 & 1.3 & 9.1 & 12.1 \\
    MetricHMSR~\cite{song2026metrichmsr}$^\ddagger$ & CVPR 2026 & 72.1 & 199.5 & 1.4 & -- & -- \\
    GVHMR + HTD-Refine~\cite{wei2026natural}$^\ddagger$ & CVPR 2026 & 69.2 & 192.4 & 1.5 & \rankA{7.2} & 5.7 \\
    DuoMo~\cite{wang2026duomo}$^\ddagger$ & CVPR 2026 & 67.6 & 171.6 & 1.2 & \rankC{8.7} & \rankB{3.7} \\
    \midrule
    \multicolumn{7}{@{}l}{\textit{Agentic geometric perception (ours)}} \\
    GPT-6 Astra (Codex) & -- & \rankA{52.4} & \rankA{132.4} & \rankA{0.91} & \rankB{7.5} & 4.9 \\
    Claude Opus 5.5 (Claude Code) & -- & \rankC{53.7} & \rankC{139.0} & \rankB{1.05} & \rankA{7.2} & 4.5 \\
    Gemini 4 Argon (Antigravity CLI) & -- & \rankB{53.2} & \rankB{138.0} & \rankC{1.11} & 9.2 & 5.3 \\
    Kimi K3.1 (Kimi Code) & -- & 63.0 & 172.4 & 1.38 & 35.9 & 10.0 \\
    \bottomrule
  \end{tabular}}
\end{table}

%% file: sec/tables/tab_mdepth.tex
\begin{table}[t]
  \centering
  \caption{\textbf{Metric depth on HAMMER}~\cite{jung2023importance} \textbf{and DIODE}~\cite{vasiljevic2019diode}.
    Rel is the mean relative depth error, and $\delta_1$ is the percentage of pixels within a factor of 1.25 of the ground truth.
    $^\ddagger$Model provided to the agent as a tool.}
  \label{tab:mdepth}
  \small
  \setlength{\tabcolsep}{5pt}
  \resizebox{\linewidth}{!}{%
  \begin{tabular}{@{}ll cc cc@{}}
    \toprule
    & & \multicolumn{2}{c}{HAMMER} & \multicolumn{2}{c}{DIODE} \\
    \cmidrule(lr){3-4} \cmidrule(l){5-6}
    Method & Venue & Rel\,$\downarrow$ & $\delta_1$\,$\uparrow$ & Rel\,$\downarrow$ & $\delta_1$\,$\uparrow$ \\
    \midrule
    \multicolumn{6}{@{}l}{\textit{Monocular metric depth models}} \\
    UniDepth V2 (ViT-L)~\cite{piccinelli2025unidepthv2} & TPAMI 2025 & 43.1 & 40.0 & 39.2 & 48.1 \\
    Depth Pro~\cite{bochkovskiy2025depth} & ICLR 2025 & 40.7 & 58.4 & 30.6 & 41.9 \\
    Depth Anything V2 (metric, indoor)~\cite{yang2024depthanythingv2} & NeurIPS 2024 & 60.5 & 36.5 & 38.6 & 30.0 \\
    UniK3D (ViT-L)~\cite{piccinelli2025unik3d} & CVPR 2025 & 34.9 & 51.7 & 16.2 & 70.5 \\
    MoGe-2 (ViT-L)~\cite{wang2026moge} & NeurIPS 2025 & 29.3 & 68.6 & 15.9 & 70.3 \\
    MoGe-3 (ViT-L)~\cite{kong2026fine}$^\ddagger$ & NeurIPS 2026 & \rankB{27.1} & 65.2 & 15.9 & 70.4 \\
    MoGe-3 (ViT-G)~\cite{kong2026fine} & NeurIPS 2026 & 38.5 & 61.1 & 16.2 & 74.8 \\
    Depth Anything 3 (nested)~\cite{lin2025depth} & ICLR 2026 & \rankA{23.6} & \rankB{71.4} & 18.6 & 66.2 \\
    \midrule
    \multicolumn{6}{@{}l}{\textit{Agentic geometric perception (ours)}} \\
    GPT-6 Astra (Codex) & -- & 33.3 & 68.6 & \rankC{14.0} & 76.6 \\
    Claude Opus 5.5 (Claude Code) & -- & \rankC{28.8} & \rankA{74.3} & \rankA{13.5} & \rankA{79.4} \\
    Gemini 4 Argon (Antigravity CLI) & -- & 31.2 & 66.4 & \rankB{13.8} & \rankB{79.1} \\
    Kimi K3.1 (Kimi Code) & -- & 32.8 & \rankC{68.9} & 14.1 & \rankC{77.2} \\
    \bottomrule
  \end{tabular}}
\end{table}

%% file: sec/tables/tab_layeredflow.tex
\begin{table}[t]
  \centering
  \caption{\textbf{Stereo matching on LayeredFlow}~\cite{wen2024layeredflow}.
    bad-$t$ is the percentage of points whose disparity error exceeds $t$ pixels, and EPE is the mean disparity error in pixels.}
  \label{tab:layeredflow}
  \small
  \setlength{\tabcolsep}{5pt}
  \resizebox{\columnwidth}{!}{%
  \begin{tabular}{@{}ll cccc@{}}
    \toprule
    Method & Venue & bad-1\,$\downarrow$ & bad-3\,$\downarrow$ & bad-5\,$\downarrow$ & EPE\,$\downarrow$ \\
    \midrule
    \multicolumn{6}{@{}l}{\textit{Stereo matching models}} \\
    Stereo Anywhere~\cite{Bartolomei_2025_CVPR} & CVPR 2025 & 82.5 & 60.4 & 42.6 & 9.29 \\
    DEFOM-Stereo~\cite{jiang2025defom} & CVPR 2025 & 84.0 & 69.1 & 60.7 & 15.48 \\
    MonSter~\cite{Cheng_2025_CVPR} & CVPR 2025 & 76.6 & 58.3 & 49.2 & 12.69 \\
    S$^2$M$^2$~\cite{min2025s} & ICCV 2025 & 36.0 & 23.0 & 19.3 & 4.29 \\
    Fast-FoundationStereo~\cite{wen2026fastfoundationstereo} & CVPR 2026 & 65.4 & 45.9 & 38.6 & 9.94 \\
    FoundationStereo~\cite{wen2025foundationstereo} & CVPR 2025 & 56.2 & 35.2 & 26.8 & 6.73 \\
    \midrule
    \multicolumn{6}{@{}l}{\textit{Agentic geometric perception (ours)}} \\
    GPT-6 Astra (Codex) & -- & \rankA{23.0} & \rankB{8.4} & \rankA{1.7} & \rankA{0.87} \\
    Claude Opus 5.5 (Claude Code) & -- & \rankC{27.2} & \rankA{8.2} & \rankB{2.5} & \rankB{1.27} \\
    Gemini 4 Argon (Antigravity CLI) & -- & \rankB{25.9} & \rankC{10.3} & \rankC{4.1} & \rankC{1.36} \\
    Kimi K3.1 (Kimi Code) & -- & 58.2 & 36.5 & 27.2 & 6.97 \\
    \bottomrule
  \end{tabular}}
\end{table}

%% file: sec/tables/tab_layeredflow_flow.tex
\begin{table}[t]
  \centering
  \caption{\textbf{Optical flow on LayeredFlow}~\cite{wen2024layeredflow}.
    EPE is the end-point error in pixels, and $n$px is the percentage of points whose error is at least $n$ pixels.
    For each baseline, we report the released checkpoint achieving the lowest EPE.
    $^\dagger$Model provided to the agent as a tool.}
  \label{tab:layeredflow_flow}
  \small
  \setlength{\tabcolsep}{4pt}
  \resizebox{\columnwidth}{!}{%
  \begin{tabular}{@{}l cccc c c@{}}
    \toprule
    & \multicolumn{4}{c}{All points} & Transp. & Refl. \\
    \cmidrule(lr){2-5} \cmidrule(lr){6-6} \cmidrule(l){7-7}
    Method & EPE\,$\downarrow$ & 1px\,$\downarrow$ & 3px\,$\downarrow$ & 5px\,$\downarrow$ & EPE\,$\downarrow$ & EPE\,$\downarrow$ \\
    \midrule
    \multicolumn{7}{@{}l}{\textit{Optical flow models}} \\
    RAFT~\cite{teed2020raft} & 15.87 & 78.0 & 52.5 & 44.1 & 18.99 & 6.24 \\
    RAFT (LayeredFlow-ft)~\cite{wen2024layeredflow} & 15.29 & 78.0 & 49.9 & 40.2 & 18.28 & 6.34 \\
    GMFlow~\cite{xu2022gmflow} & 16.53 & 85.9 & 58.8 & 46.9 & 18.69 & 9.72 \\
    UniMatch~\cite{xu2023unifying} & 16.57 & 81.5 & 54.0 & 43.3 & 18.67 & 8.16 \\
    FlowFormer++~\cite{shi2023flowformer++} & 16.41 & 81.8 & 53.5 & 42.5 & 18.70 & 7.76 \\
    CCMR+~\cite{jahedi2024ccmr} & 15.15 & 75.2 & 52.5 & 44.7 & 19.58 & 1.69 \\
    MemFlow~\cite{dong2024memflow} & 19.58 & 76.3 & 54.8 & 45.3 & 22.96 & 6.53 \\
    SEA-RAFT~\cite{wang2024sea}$^\dagger$ & 16.53 & 76.1 & 52.2 & 44.2 & 19.67 & 5.95 \\
    DPFlow~\cite{morimitsu2025dpflow} & 15.53 & 71.2 & 47.7 & 37.4 & 20.06 & 1.29 \\
    FlowSeek~\cite{poggi2025flowseek} & 16.25 & 80.4 & 55.7 & 46.4 & 20.60 & 2.78 \\
    Flow-Anything~\cite{liang2025flow} & 17.66 & 75.4 & 50.2 & 38.9 & 20.13 & 7.91 \\
    MegaFlow~\cite{zhang2026megaflow} & 16.05 & 71.8 & 50.9 & 43.7 & 21.05 & \rankC{1.21} \\
    UFM~\cite{zhang2025ufm} & 17.33 & 77.3 & 54.5 & 47.5 & 22.84 & 1.46 \\
    WAFT~\cite{wang2026waft} & 12.77 & 73.8 & 47.7 & 38.8 & 16.53 & 1.78 \\
    \midrule
    \multicolumn{7}{@{}l}{\textit{Agentic geometric perception (ours)}} \\
    GPT-6 Astra (Codex) & \rankA{2.21} & \rankA{30.2} & \rankA{11.7} & \rankA{7.5} & \rankA{2.65} & \rankA{0.98} \\
    Claude Opus 5.5 (Claude Code) & \rankC{6.03} & \rankC{57.1} & \rankC{30.4} & \rankC{20.1} & \rankC{7.38} & \rankB{1.03} \\
    Gemini 4 Argon (Antigravity CLI) & \rankB{6.02} & \rankB{46.4} & \rankB{25.2} & \rankB{18.8} & \rankB{7.34} & 1.55 \\
    Kimi K3.1 (Kimi Code) & 17.86 & 78.8 & 54.5 & 45.7 & 20.97 & 6.16 \\
    \bottomrule
  \end{tabular}}
\end{table}

%% file: sec/tables/tab_nvdyn.tex
\begin{table*}[t]
  \centering
  \caption{\textbf{Dynamic view synthesis on NVIDIA Dynamic Scenes}~\cite{yoon2020novel}.
    $^\dagger$Numbers from the respective papers. $^\ddagger$Averages as reported by MoSca~\cite{lei2025mosca}.
    Gray rows perform test-time pose optimization against the held-out test images (disallowed for our agent) and are excluded from ranking; whether other published numbers use test-time pose optimization is unspecified.
    Because the target viewpoint at the first time step coincides with the first input frame, we also verify that excluding this frame yields a PSNR of 27.19 for GPT-6 Astra versus 26.02 for MoSca, confirming that the gain is not driven by the observed first frame.}
  \label{tab:nvdyn}
  \small
  \setlength{\tabcolsep}{5pt}
  \resizebox{\ifdim\width>\linewidth \linewidth\else\width\fi}{!}{%
  \begin{tabular}{@{}l ccccccc ccc@{}}
    \toprule
    & \multicolumn{7}{c}{PSNR\,$\uparrow$ per scene} & \multicolumn{3}{c}{Mean} \\
    \cmidrule(lr){2-8} \cmidrule(l){9-11}
    Method & Balloon1 & Balloon2 & Jumping & Playground & Skating & Truck & Umbrella & PSNR\,$\uparrow$ & SSIM\,$\uparrow$ & LPIPS\,$\downarrow$ \\
    \midrule
    \multicolumn{11}{@{}l}{\textit{Numbers from the respective papers}} \\
    NeRF~\cite{mildenhall2021nerf}$^\dagger$ & 19.82 & 24.37 & 20.99 & 21.07 & 23.67 & 22.73 & 21.29 & 21.99 & -- & 0.250 \\
    D-NeRF~\cite{pumarola2021d}$^\dagger$ & 19.06 & 20.76 & 22.36 & 20.18 & 22.48 & 24.10 & 21.47 & 21.48 & -- & 0.232 \\
    NR-NeRF~\cite{tretschk2021non}$^\dagger$ & 17.39 & 22.41 & 20.09 & 15.06 & 23.95 & 19.33 & 19.63 & 19.69 & -- & 0.323 \\
    NSFF~\cite{li2021neural}$^\dagger$ & 21.96 & 24.27 & 24.65 & 21.22 & 29.29 & 25.96 & 22.97 & 24.33 & -- & 0.199 \\
    DynNeRF~\cite{gao2021dynamic}$^\dagger$ & 22.36 & 27.06 & 24.68 & 24.15 & 32.66 & 28.56 & 23.26 & 26.10 & -- & 0.082 \\
    HyperNeRF~\cite{park2021hypernerf}$^\dagger$ & 13.96 & 16.57 & 18.34 & 13.17 & 21.97 & 20.61 & 18.59 & 17.60 & -- & 0.367 \\
    TiNeuVox~\cite{fang2022fast}$^\dagger$ & 17.30 & 19.06 & 20.81 & 13.84 & 23.32 & 23.86 & 20.00 & 19.74 & -- & 0.285 \\
    RoDynRF~\cite{liu2023robust}$^\dagger$ & 22.37 & 26.19 & 25.66 & 24.96 & 28.68 & 29.13 & 24.26 & 25.89 & -- & \rankC{0.065} \\
    DynPoint~\cite{zhou2023dynpoint}$^\dagger$ & 22.77 & 27.63 & 24.69 & 25.37 & 31.34 & \rankC{29.30} & 24.59 & 26.53 & -- & 0.068 \\
    Casual-FVS~\cite{lee2024fast}$^\dagger$ & \rankB{23.76} & 24.15 & 23.45 & 22.19 & 29.98 & 25.22 & 23.24 & 24.57 & -- & 0.081 \\
    CTNeRF~\cite{miao2024ctnerf}$^\dagger$ & 22.19 & 26.86 & 24.35 & 24.28 & 33.51 & 28.27 & 23.48 & 26.17 & -- & 0.082 \\
    SplineGS~\cite{park2025splinegs}$^\dagger$ & \rankA{24.43} & \rankB{28.37} & 25.50 & 24.19 & 33.72 & 28.66 & \rankA{25.61} & \rankC{27.21} & -- & \rankA{0.053} \\
    MonoNeRF~\cite{tian2023mononerf}$^\ddagger$ & -- & -- & -- & -- & -- & -- & -- & 25.62 & -- & 0.106 \\
    4DGS~\cite{wu20244d}$^\ddagger$ & -- & -- & -- & -- & -- & -- & -- & 21.45 & -- & 0.199 \\
    D-NPC~\cite{kappel2025d}$^\ddagger$ & -- & -- & -- & -- & -- & -- & -- & 25.64 & -- & 0.109 \\
    Gaussian Marbles~\cite{stearns2024dynamic}$^\ddagger$ & -- & -- & -- & -- & -- & -- & -- & 22.32 & -- & 0.129 \\
    \textcolor{gray}{MoSca~\cite{lei2025mosca}$^\dagger$, test poses optimized} & \textcolor{gray}{--} & \textcolor{gray}{--} & \textcolor{gray}{--} & \textcolor{gray}{--} & \textcolor{gray}{--} & \textcolor{gray}{--} & \textcolor{gray}{--} & \textcolor{gray}{26.72} & \textcolor{gray}{--} & \textcolor{gray}{0.070} \\
    \textcolor{gray}{USplat4D~\cite{guo2026uncertainty}$^\dagger$ on MoSca, test poses optimized} & \textcolor{gray}{--} & \textcolor{gray}{--} & \textcolor{gray}{--} & \textcolor{gray}{--} & \textcolor{gray}{--} & \textcolor{gray}{--} & \textcolor{gray}{--} & \textcolor{gray}{26.93} & \textcolor{gray}{0.855} & \textcolor{gray}{0.070} \\
    \midrule
    \multicolumn{11}{@{}l}{\textit{Evaluated by us with the same scorer}} \\
    MoSca~\cite{lei2025mosca} & 23.27 & 27.30 & 24.65 & 24.28 & 33.38 & 27.62 & \rankC{25.07} & 26.51 & 0.854 & 0.067 \\
    \textcolor{gray}{MoSca~\cite{lei2025mosca}, test poses optimized} & \textcolor{gray}{23.58} & \textcolor{gray}{27.65} & \textcolor{gray}{25.08} & \textcolor{gray}{24.30} & \textcolor{gray}{33.64} & \textcolor{gray}{27.79} & \textcolor{gray}{25.34} & \textcolor{gray}{26.77} & \textcolor{gray}{0.854} & \textcolor{gray}{0.069} \\
    GPT-6 Astra (Codex) & 23.28 & \rankA{28.61} & \rankA{27.16} & \rankB{25.57} & \rankA{36.25} & \rankA{29.88} & \rankB{25.49} & \rankA{28.03} & \rankA{0.879} & \rankA{0.053} \\
    Claude Opus 5.5 (Claude Code) & \rankC{23.63} & 27.75 & \rankC{26.90} & \rankA{26.00} & \rankB{36.01} & 29.18 & 23.74 & \rankB{27.60} & \rankB{0.872} & 0.073 \\
    Gemini 4 Argon (Antigravity CLI) & 22.46 & \rankC{28.12} & 26.43 & 24.24 & \rankC{34.18} & \rankB{29.56} & 24.91 & 27.13 & \rankC{0.869} & \rankB{0.058} \\
    Kimi K3.1 (Kimi Code) & 21.89 & 27.99 & \rankB{26.94} & \rankC{25.54} & 30.74 & 26.31 & 24.64 & 26.29 & 0.858 & 0.067 \\
    \bottomrule
  \end{tabular}}
\end{table*}

%% file: sec/tables/tab_snvs.tex
\begin{table*}[t]
  \centering
  \caption{\textbf{Static view synthesis on Mip-NeRF 360}~\cite{barron2022mip}.
    $^\dagger$Numbers from the respective papers.}
  \label{tab:snvs}
  \small
  \setlength{\tabcolsep}{5pt}
  \begin{tabular}{@{}l ccc ccc@{}}
    \toprule
    & \multicolumn{3}{c}{12 views} & \multicolumn{3}{c}{24 views} \\
    \cmidrule(lr){2-4} \cmidrule(l){5-7}
    Method & PSNR\,$\uparrow$ & SSIM\,$\uparrow$ & LPIPS\,$\downarrow$ & PSNR\,$\uparrow$ & SSIM\,$\uparrow$ & LPIPS\,$\downarrow$ \\
    \midrule
    \multicolumn{7}{@{}l}{\textit{Numbers from the respective papers}} \\
    FSGS~\cite{zhu2024fsgs}$^\dagger$ & -- & -- & -- & 23.70 & 0.745 & 0.220 \\
    LoopSparseGS~\cite{bao2025loopsparsegs}$^\dagger$ & -- & -- & -- & 24.09 & 0.755 & 0.226 \\
    NexusGS~\cite{zheng2025nexusgs}$^\dagger$ & -- & -- & -- & 23.86 & 0.753 & 0.206 \\
    DropGaussian~\cite{park2025dropgaussian}$^\dagger$ & 19.74 & 0.577 & 0.364 & 24.13 & 0.762 & 0.225 \\
    StereoGS~\cite{yuan2026stereogs}$^\dagger$ & 20.25 & 0.618 & 0.312 & 24.18 & 0.775 & 0.222 \\
    StereoGS with DropGaussian~\cite{yuan2026stereogs}$^\dagger$ & 20.51 & 0.625 & \rankC{0.309} & 24.25 & 0.783 & 0.206 \\
    \midrule
    \multicolumn{7}{@{}l}{\textit{Evaluated by us with the same scorer}} \\
    3D Gaussian Splatting~\cite{kerbl20233d} & 18.84 & 0.546 & 0.374 & 23.61 & 0.750 & 0.227 \\
    DropGaussian~\cite{park2025dropgaussian} & 19.49 & 0.571 & 0.371 & 24.02 & 0.761 & 0.226 \\
    GPT-6 Astra (Codex) & \rankA{21.66} & \rankA{0.683} & \rankA{0.265} & \rankA{25.22} & \rankA{0.824} & \rankA{0.151} \\
    Claude Opus 5.5 (Claude Code) & \rankB{21.61} & \rankB{0.660} & 0.310 & \rankB{25.17} & \rankB{0.821} & \rankB{0.156} \\
    Gemini 4 Argon (Antigravity CLI) & \rankC{20.96} & \rankC{0.655} & \rankB{0.274} & \rankC{24.77} & \rankC{0.805} & \rankC{0.169} \\
    Kimi K3.1 (Kimi Code) & 19.51 & 0.585 & 0.356 & 22.81 & 0.732 & 0.225 \\
    \bottomrule
  \end{tabular}
\end{table*}